%% file: main.tex
\documentclass[10pt,twocolumn,letterpaper]{article}

\usepackage[pagenumbers]{cvpr}

\input{preamble}

\definecolor{cvprblue}{rgb}{0.21,0.49,0.74}
\usepackage[pagebackref,breaklinks,colorlinks,allcolors=cvprblue]{hyperref}

\input{macro}

\usepackage[capitalize]{cleveref}
\usepackage{multirow}
\Crefname{section}{Sec.}{Secs.}
\Crefname{section}{Section}{Sections}
\Crefname{table}{Table}{Tables}
\crefname{table}{Tab.}{Tabs.}
\usepackage[table]{xcolor}

\def\confName{CVPR}
\def\confYear{2027}

\title{Many-to-Many Relationship between Semantics and Hyperspectral Reflectance
}

\author{
Juhyung Choi$^{1}$ \quad
Seokjun Choi$^{1}$ \quad
Suhyun Shin$^{1}$ \quad
Hoon-Gyu Chung$^{1}$
\\
Sohyun Lee$^{1}$ \quad
Suha Kwak$^{1}$ \quad
Seung-Hwan Baek$^{1}$
\\[0.6em]
\large $^{1}$POSTECH
}

\begin{document}

\twocolumn[{%
\renewcommand\twocolumn[1][]{#1}%
\maketitle
\vspace{-2.0em}
\centering
\includegraphics[width=\linewidth]{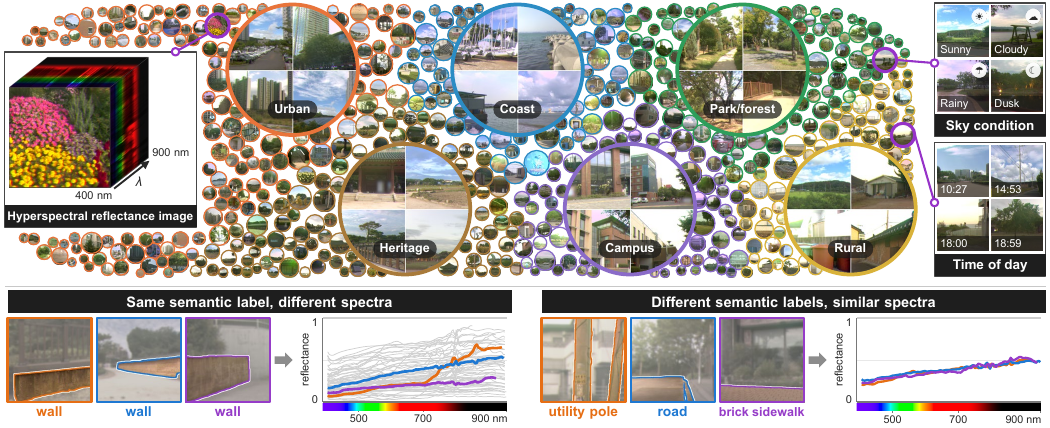}

\vspace{-3.0mm}
\captionof{figure}{
We introduce a hyperspectral reflectance (HSR) dataset and semantic--HSR library which reveals that semantic labels and HSR are related many-to-many.
Top: calibrated hyperspectral images of diverse scenes captured across environments, sky conditions, and times of day.
Bottom: median reflectance of the outlined regions. The same label covers different HSR (left; gray: other regions labeled `wall'), and different labels share nearly the same HSR (right).
}
\vspace{2.0mm}
\label{fig:teaser}
}]

\input{sec/0_abstract}

\input{sec/1_intro}
\input{sec/2_related}
\input{sec/3_datasets}
\input{sec/4_framework}

\input{sec/5_analysis}

\input{sec/6_Applications}
\input{sec/7_conclusion}

\section*{LLM Usage Statement}
We used LLMs and generative AI tools as follows.
\textbf{Writing.}
ChatGPT (OpenAI) and Claude (Anthropic) assisted in editing and revising the text of the manuscript, including grammar correction and wording refinement.
\textbf{Figures and code.}
Claude assisted in writing the plotting and analysis scripts for some figures and tables.
\textbf{Method.}
Two pretrained models are components of our framework: Qwen2.5-VL proposes the candidate noun phrases from which semantic labels are built (Sec.~\ref{sec:semantic_to_hsr}), and Qwen3 splits a text query into an object description and metadata constraints (Sec.~\ref{sec:hsr_to_semantic}).
All entries of the semantic--HSR library were verified by human annotators.
The research ideas, experimental design, and conclusions are the authors' own; the authors reviewed and verified all AI-assisted text, code, and results and take full responsibility for the content of the paper.
{
    \small
    \bibliographystyle{ieeenat_fullname}
    \bibliography{main}
}

\end{document}


\setcounter{page}{1}
\maketitlesupplementary

\renewcommand\thesection{\Alph{section}}
\setcounter{table}{0}
\renewcommand\thetable{S\arabic{table}}
\setcounter{figure}{0}
\renewcommand\thefigure{S\arabic{figure}}
\setcounter{equation}{0}
\renewcommand\theequation{S\arabic{equation}}

\noindent
This supplementary material provides details that complement the main paper:
\begin{itemize}
    \item \textbf{\cref{sec:supp_acquisition}:} imaging system, capture protocol, and calibration,
    \item \textbf{\cref{sec:supp_spec}:} detailed specification of the released dataset and library,
    \item \textbf{\cref{sec:supp_annotation}:} each step of the annotation pipeline with its parameters, and the labeling guideline,
    \item \textbf{\cref{sec:supp_stats}:} additional dataset statistics,
    \item \textbf{\cref{sec:supp_app}:} further uses of the library: comparison with a laboratory library, checking a segmented region in reflectance, and a class-wise benchmark for RGB-to-HSR reconstruction, and
    \item \textbf{\cref{sec:supp_limits}:} limitations of the global illumination calibration and of shadow handling.
\end{itemize}
Figures, tables, and equations of this document are numbered with the prefix S; all other references point to the main paper.

\input{sec_supp/A_acquisition}

\input{sec_supp/B_specification}
\input{sec_supp/C_annotation}

\input{sec_supp/D_statistics}
\input{sec_supp/E_applications}

\input{sec_supp/F_limitations}

{
    \small
    \bibliographystyle{ieeenat_fullname}
    \bibliography{main,supple}
}

%% file: preamble.tex
\usepackage[table]{xcolor}
\usepackage{booktabs}
\definecolor{tabGreen}{HTML}{DDF0E3}
\definecolor{tabRed}{HTML}{FADBD8}
\definecolor{tabYellow}{HTML}{FCF3CF}

\definecolor{greenLight}{HTML}{E8F8F2}  %
\definecolor{greenStrong}{HTML}{A9DFBF} %

\definecolor{redLight}{HTML}{FDEDEC}    %
\definecolor{redStrong}{HTML}{F5B7B1}   %

\newcommand{\tabspec}[1]{\raisebox{-0.5\height}{#1}}

%% file: macro.tex
\newcommand{\cm}{\checkmark}

%% file: sec/0_abstract.tex
\begin{abstract}
 Humans understand scenes through semantic concepts, and computer vision has long studied semantic understanding from RGB images.
Hyperspectral reflectance (HSR) images, which record a dense reflectance spectrum at every pixel, have instead been used to analyze material properties without relying on semantics.
Semantic concepts and HSR are related many-to-many---a concept exhibits diverse spectra, and a spectrum may correspond to several concepts---yet their relation remains largely unexplored, especially in the wild.
To study this semantic--HSR relation, we introduce a dataset, an analysis framework, and a library built from them.
The dataset consists of 871 outdoor scenes captured with a portable snapshot hyperspectral platform, each with hyperspectral reflectance and radiance images and an illumination spectrum, along with capture metadata.
The framework retrieves the HSRs of image regions described by text and, conversely, finds regions whose spectra resemble an input spectrum, together with their semantic labels.
Applying this framework to the dataset, with human verification, we build a semantic--HSR library of 1,884 spectral groups (spectrally uniform regions), each stored with its semantic label, pseudo-material label, and representative HSR.
Analyzing this library, we find that this many-to-many relation is closely tied to material.
The dataset, library, and framework support research on spectrum-aware open-vocabulary segmentation, material-aware scene understanding, and spectral retrieval.
\end{abstract}

%% file: sec/1_intro.tex
\section{Introduction}
\label{sec:intro}
Conventional RGB imaging records scene radiance through three broad spectral bands.
Hyperspectral imaging instead captures radiance across many narrow spectral bands, providing detailed spectral information for material analysis~\cite{goetz1985imaging, khan2018modern, lu2014medical, van2012multi, mishra2017close}.
Because radiance depends on both surface reflectance and illumination, hyperspectral reflectance (HSR), obtained by accounting for the illumination, is commonly used as a more direct basis for characterizing material properties.

HSR represents wavelength-dependent reflectance tied to material properties.
Humans, in contrast, describe and understand scenes through semantic concepts, such as `grass', `water', and `soil', which have commonly been modeled in computer vision using RGB images.
For better material understanding, bridging semantic concepts and HSR is important, and that requires addressing two complementary questions: which spectra are associated with a given semantic concept~\cite{kokaly2017usgs, meerdink2019ecostress}, and which semantic concepts are associated with a given spectrum.
We refer to this connection as the \emph{semantic--HSR relation}.
Understanding this relation allows the physically informative measurements of HSR to be interpreted alongside the semantic knowledge expressed in natural language.

The semantic--HSR relation is inherently many-to-many and therefore statistical, as studies of spectral variability suggest~\cite{somers2011endmember, borsoi2021spectral}.
One concept can cover diverse HSRs: a `wall' may be concrete, brick, or painted metal, and even a single material such as asphalt changes with age and wear~\cite{herold2004spectrometry, herold2005spectral}.
Even a more specific concept, such as `strawberry', exhibits smaller but still meaningful spectral variation due to ripeness~\cite{elmasry2007hyperspectral}.
Conversely, regions described by different concepts, such as a `road' and a `sidewalk', may have nearly the same HSR.
Moreover, the semantic concepts that describe real-world scenes are open-ended and cannot be restricted to a predefined label set.

Despite this many-to-many nature, the semantic--HSR relation has not been examined across diverse concepts in the wild.
Existing annotated datasets focus on predefined classes, such as land-cover classes in airborne imagery~\cite{indian_pines,debes2014hyperspectral} or driving and facade classes in ground-level scenes~\cite{winkens2017hyko,you2019hyperspectral,gutierrez2023hsi,habili2022hyperspectral, shen2023urban, hanson2023hyper}, limiting the range of semantic concepts that can be explored.
Other datasets provide radiance~\cite{chakrabarti2011statistics, arad2022ntire}, whose dependence on illumination complicates comparisons across scenes, or reflectance~\cite{yasuma2010generalized, foster2022colour, du2025automatic}, but none of them includes semantic annotations. %

We introduce an HSR dataset, an analysis framework, and a semantic--HSR library that together link measured HSR to semantic concepts expressed in open-vocabulary text.
To collect the dataset, we build a portable snapshot acquisition platform and capture 871 outdoor scenes across diverse environments, sky conditions, and times of day~(Fig.~\ref{fig:teaser}, top).
Each scene provides an HSR image with 125 spectral bands spanning 400--900\,nm, a hyperspectral radiance image, and an illumination spectrum, together with capture metadata such as sky condition, capture time, and environment type.

Given open-vocabulary text describing a semantic concept, our framework retrieves the corresponding image regions in our dataset and their HSRs; given a spectrum, it finds regions with similar HSRs and their semantic labels.
It combines a pretrained vision--language model~\cite{bai2025qwen25vltechnicalreport}, a promptable segmentation model~\cite{carion2026sam}, and spectral grouping.
Applying it to the dataset, with human verification, we build a semantic--HSR library of 1,884 spectral groups, each with its semantic label, pseudo-material label, and representative HSR.

Analyzing the library, we find that this many-to-many relation is closely tied to material (Sec.~\ref{sec:analysis}).
Semantic labels tied to one material, such as `grass', have consistent HSRs across scenes (similar in 65\% of pairs), labels such as `roof' do not (20\%, about the same as for arbitrary spectral groups), and different labels of similar materials, such as `sidewalk' and `road', share HSRs.
As an application, two 3.2\,m pixels of an airborne scene from another sensor, both labeled `roads', retrieve asphalt and sand surfaces from our library, respectively (Sec.~\ref{sec:ana_enables}).
We will publicly release the dataset, semantic--HSR library, and framework.

%% file: sec/2_related.tex
\section{Related Work}
\label{sec:related}

\paragraph{Semantic analysis of RGB images.}
RGB image datasets have established a strong foundation for connecting visual observations with semantic concepts. ImageNet pioneered organizing diverse images through a semantic hierarchy~\cite{deng2009imagenet}, and MINC provides material annotations for recognition and segmentation in natural images~\cite{bell2015material}. 

Beyond predefined classes, recent models align images with open-vocabulary text~\cite{radford2021learning}, describe scenes in natural language~\cite{liu2023visual, bai2025qwen25vltechnicalreport}, and segment the regions specified by text or by points and boxes~\cite{ghiasi2022scaling, li2022language, kirillov2023segment, ravi2025sam, carion2026sam}.
However, RGB images record only three broad spectral bands and cannot preserve the spectral variation across wavelengths that enables detailed material understanding.
In contrast, our dataset records HSR at every pixel, that is, reflectance in 125 narrow, contiguous spectral bands, which provides a more direct basis for characterizing material properties.
Our semantic--HSR library links this HSR to the open-vocabulary concepts that such models provide.

\begin{table}[t]
  \centering
  \scriptsize
  \setlength{\tabcolsep}{2.6pt}
  \renewcommand{\arraystretch}{1.08}
  \newcommand{\cY}{\cellcolor{tabGreen}}
  \newcommand{\cN}{\cellcolor{tabRed}$\times$}
  \newcommand{\cP}{\cellcolor{tabYellow}$\triangle$}
  \begin{tabular}{@{}llrrccc}
    \toprule
     & \multicolumn{3}{c}{Properties} & & \multicolumn{2}{c}{Labels} \\
    \cmidrule(lr){2-4} \cmidrule(l){6-7}
    Dataset & Domain & Scenes & Bands & HSR & Semantic & Material \\
    \midrule
    Harvard~\cite{chakrabarti2011statistics} & In/outdoor & 77 & 31 & \cN & \cN & \cN \\
    ARAD-1K~\cite{arad2022ntire} & In/outdoor & 1,000 & 31 & \cN & \cN & \cN \\
    CAVE~\cite{yasuma2010generalized} & Laboratory & 32 & 31 & \cY\cm & \cN & \cN \\
    BJTU-UVA~\cite{du2025automatic} & Outdoor & 765 & 204 & \cY\cm & \cN & \cN \\
    \midrule
    Indian Pines~\cite{indian_pines} & Airborne & 1 & 220 & \cN & \cY 16 & \cN \\
    AeroRIT~\cite{rangnekar2020aerorit} & Airborne & 1 & 372 & \cY\cm & \cY 5 & \cN \\
    \midrule
    HyKo~\cite{winkens2017hyko} & Driving & -- & 16/25 & \cY\cm & \cY 10 & \cY 8 \\
    HS-City V2~\cite{shen2023urban} & Driving & 1,330 & 128 & -- & \cY 19 & \cN \\
    HSI-Drive~\cite{gutierrez2023hsi} & Driving & 752 & 25 & \cY\cm & \cY 10 & \cP \\
    Hyper-Drive~\cite{hanson2023hyper} & Driving & 500 & 33 & \cN & \cY 11 & \cP \\
    LIB-HSI~\cite{habili2022hyperspectral} & Facades & 513 & 204 & \cY\cm & \cY 44 & \cP \\
    \midrule
    \textbf{Ours} & Outdoor & 871 & 125 & \cY\cm & \cY 188 & \cY 15 \\
    \bottomrule
  \end{tabular}
  \caption{\textbf{Comparison with hyperspectral datasets.}
  Top: no labels; middle: airborne; bottom: ground-level with labels.
  HSR: reflectance provided. Labels: number of classes; $\triangle$: some semantic classes name materials. --: not reported.}
  \label{tab:dataset_comparison}
  \vspace{-3mm}
\end{table}

\paragraph{Hyperspectral datasets and libraries.}
Existing hyperspectral radiance datasets~\cite{chakrabarti2011statistics, arad2016sparse, arad2022ntire} retain the influence of scene illumination, which makes spectra hard to compare across scenes (Tab.~\ref{tab:dataset_comparison}).
Reflectance datasets remove this dependence but were built for other purposes: CAVE~\cite{yasuma2010generalized} captures objects in the laboratory, Foster~\cite{foster2022colour} provide 50 outdoor scenes for color constancy studies, and BJTU-UVA~\cite{du2025automatic} targets spectral calibration.
None of them includes semantic annotations.
Where annotations exist, they follow predefined classes in a specific domain, such as building facades~\cite{habili2022hyperspectral}, airborne land cover~\cite{indian_pines, debes2014hyperspectral, rangnekar2020aerorit}, or driving scenes~\cite{winkens2017hyko, you2019hyperspectral, gutierrez2023hsi, shen2023urban, hanson2023hyper}.
Our dataset instead provides HSR and radiance images and illumination spectra of in-the-wild outdoor scenes across environments, sky conditions, and times of day; semantic labels come from our semantic--HSR library.
The closest counterparts of this library are spectral libraries such as ECOSTRESS and USGS~\cite{meerdink2019ecostress, kokaly2017usgs}, which provide laboratory reference spectra of identified natural and man-made materials but not the spectral distributions of semantic regions in everyday scenes.
Our library stores HSRs measured in such scenes, each with an open-vocabulary semantic label and a pseudo-material label.
This allows the HSR distribution of a semantic label to be examined across scenes, and each HSR to be traced back to the scene in which it occurs.

\begin{figure}[!t]
    \centering
    \includegraphics[width=0.98\linewidth]{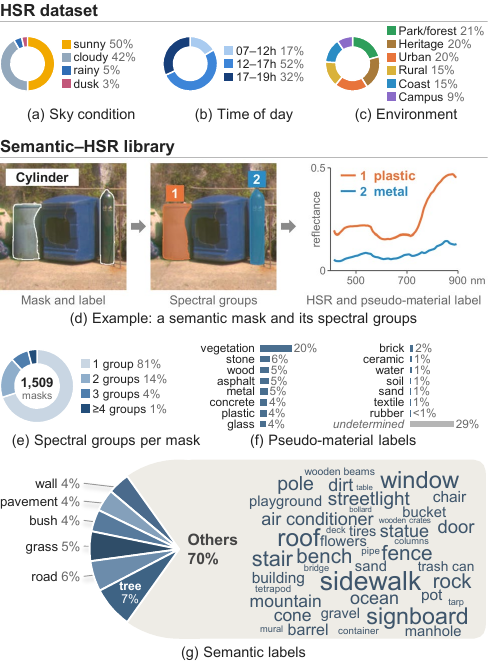}
    \vspace{-3mm}
    \caption{{\textbf{HSR dataset and semantic--HSR library.}
    (a--c)~Scenes in the dataset by sky condition, time of day, and environment.
    (d--g)~The library, built from the dataset: each semantic mask splits into spectral groups, each with its own HSR and pseudo-material label (d).
    Distributions of (e)~spectral groups per mask, (f)~pseudo-material labels of the 1,884 spectral groups, and (g)~semantic labels of the 1,509 masks.
    }
    }
    \label{fig:fig2_dataset_stats}
    \vspace{-4mm}
\end{figure}

\paragraph{Hyperspectral image analysis.}
Prior work on hyperspectral image analysis has studied semantic segmentation and spectral decomposition.
Semantic analysis methods exploit spectral information for point-supervised segmentation~\cite{ren2024point}, adapt pretrained vision models to hyperspectral inputs~\cite{hurtado2026hyperspectral}, and incorporate spectral-angle cues into interactive segmentation~\cite{roddan2025samsa}.
Spectral unmixing represents pixel spectra using endmember signatures and their abundances~\cite{keshava2002spectral, bioucas2012hyperspectral}, with approaches addressing geometry-based endmember extraction~\cite{nascimento2005vertex}, spectral variability~\cite{veganzones2014new,hong2018augmented,borsoi2021spectral,somers2011endmember}, and learning-based decomposition~\cite{ghosh2022hyperspectral,perez2025unmix}. 
These segmentation methods assign spectra to predefined classes or to a prompted region, while unmixing decomposes spectra without semantics and treats spectral variability as a nuisance.
We instead study the semantic--HSR relation itself: our framework links open-vocabulary text and measured HSRs in both directions, and our analysis measures how widely the HSRs of a semantic label vary, which labels share HSRs, and to what extent material accounts for both.

%% file: sec/3_datasets.tex
\begin{figure}[!t]
    \centering
    \includegraphics[width=\linewidth]{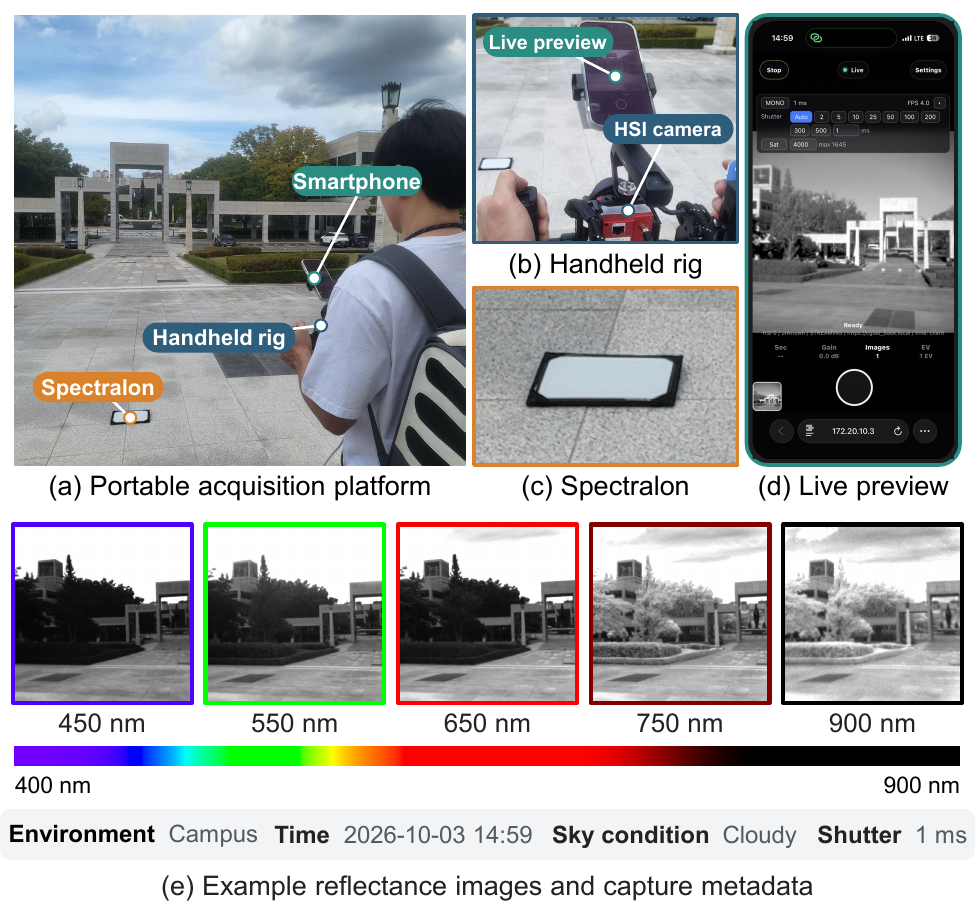}
    \vspace{-6.5mm}
    \caption{
        \textbf{Portable acquisition platform.}
        (a) Portable acquisition platform.
        (b) Snapshot hyperspectral camera mounted on a handheld rig with a smartphone.
        (c) Spectralon for illumination calibration.
        (d) Smartphone application for live preview and capture control.
        (e) Example reflectance images and capture metadata.
    }
    \label{fig:fig2_capturesystem}
    \vspace{-3mm}
\end{figure}

\begin{figure*}[!t]
    \centering
    \includegraphics[width=\linewidth]{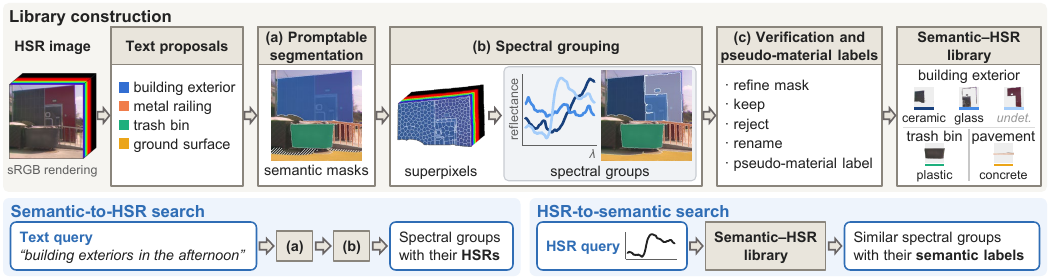}
    \caption{
        \textbf{Framework.}
        \emph{Top}: library construction (Sec.~\ref{sec:semantic_to_hsr}). For each noun phrase proposed by a VLM~\cite{bai2025qwen25vltechnicalreport}, (a) promptable segmentation~\cite{carion2026sam} gives a semantic mask (hatched: removed shadow), (b) the mask is split into spectral groups by reflectance, and (c) annotators verify the result and assign pseudo-material labels.
        \emph{Bottom}: semantic-to-HSR and HSR-to-semantic search (Sec.~\ref{sec:hsr_to_semantic}).
    }
    \label{fig:fig4_annot}
    \vspace{-3mm}
\end{figure*}

\section{HSR Dataset}
\label{sec:dataset}

\paragraph{Dataset specifications.}
Our dataset contains 871 outdoor scenes acquired over 22 capture sessions between April and November 2026.
The dataset spans sunny, cloudy, rainy, and dusk conditions, with scenes captured during daylight hours, across urban areas, coastal areas, parks and forests, campuses, heritage sites, and rural environments (Fig.~\ref{fig:fig2_dataset_stats}(a--c)).
For each scene, the dataset provides:
\begin{itemize}
    \item \textbf{Hyperspectral reflectance image \(R\):}
    a reflectance cube with \(410\times410\) spatial pixels and 125 spectral bands spanning 400--900~nm at approximately 4~nm intervals.
    \item \textbf{Hyperspectral radiance image \(I\):}
    a spectral radiance cube in
    \(\mathrm{W\,m^{-2}\,sr^{-1}\,nm^{-1}}\),
    with the same spatial and spectral dimensions as the reflectance \(R\).
    \item \textbf{Illumination spectrum \(L\):}
    the spectral radiance of a Spectralon target measured under representative scene illumination, expressed in the same units as \(I\). %
\end{itemize}
Each scene also comes with capture metadata: exposure time, capture time, sky condition, environment type, and the valid spectral bands of the capture.
The dataset itself contains no semantic or material labels; these are provided by the semantic--HSR library, which we build from the dataset (Sec.~\ref{sec:annot}).

\paragraph{Portable acquisition platform and capture protocol.}
\label{sec:img_sys}
To acquire our HSR dataset in the wild, we built a portable acquisition platform shown in Fig.~\ref{fig:fig2_capturesystem}(a).
The platform consists of a Cubert X20 snapshot hyperspectral camera~\cite{cubert_x20} on a handheld rig, a smartphone for live preview and saturation monitoring, and a laptop carried in a backpack; implementation details are given in the supplementary material.
At each site, we first capture a Spectralon white-reference target positioned under illumination representative of the site, as shown in Fig.~\ref{fig:fig2_capturesystem}(c). 
We then remove the Spectralon and capture scenes at the site while the illumination remains stable.
We repeat the Spectralon measurement when moving to a new site, after a substantial time interval, or whenever the illumination visibly changes.
Each scene is thus paired with a Spectralon measurement acquired under similar illumination conditions.

\paragraph{Reflectance estimation and reliability.}
\label{sec:calib}
Assuming diffuse surface reflection, we estimate the reflectance at each pixel by normalizing its radiance \(I\) with the illumination spectrum \(L\) paired with the scene (Fig.~\ref{fig:fig2_capturesystem}(c)):
\begin{equation}
    R(\lambda) = \frac{I(\lambda)}{L(\lambda)}.
    \label{eq:reflectance}
\end{equation}
This estimate is limited in two ways.
First, the same \(L\) is used for all pixels of a scene.
This shared-illumination assumption fails where a region receives illumination that differs from that on the Spectralon target, most notably in shadows, which we remove from semantic masks (Sec.~\ref{sec:semantic_to_hsr}).
Second, where the Spectralon signal is low, the normalization amplifies noise.
We therefore mark as valid the bands of each capture at which the Spectralon signal is neither too dark nor saturated (10--98\% of the sensor range, with fewer than 2\% of its pixels at the limit) and record them in the capture metadata.
All spectral comparisons in Sec.~\ref{sec:analysis} use only the valid bands shared by both spectra.

%% file: sec/4_framework.tex
\section{Semantic--HSR Library and Framework}
\label{sec:annot}
The dataset provides an HSR at every pixel but no semantics.
Semantic labels describe image regions, such as an object or a surface, so relating the two requires many regions that each carry one label and a single HSR.
Manual annotation alone is impractical for this: the label vocabulary is open-ended, and a labeled region often mixes several HSRs (Fig.~\ref{fig:fig2_dataset_stats}(d)).
Our framework (Fig.~\ref{fig:fig4_annot}) has two roles: it builds such regions into the semantic--HSR library (Sec.~\ref{sec:semantic_to_hsr}), and it searches and compares them for analysis (Sec.~\ref{sec:hsr_to_semantic}).

\subsection{Library Specifications}
\label{sec:library_spec}
For each scene it covers, the library provides three components (Fig.~\ref{fig:fig2_dataset_stats}(d--g)):
\begin{itemize}
    \item \textbf{Semantic masks:}
    image regions, each with an open-vocabulary semantic label.
    \item \textbf{Spectral groups:}
    the parts into which each semantic mask is divided by HSR similarity, each with a representative HSR.
    \item \textbf{Pseudo-material labels:}
    the material that each spectral group appears to be made of, judged from its appearance.
\end{itemize}
Each spectral group is one library entry: it carries the semantic label of its mask, its own pseudo-material label and representative HSR, and a reference to its scene.
The library contains 1,884 spectral groups from 1,509 semantic masks with 188 distinct semantic labels after merging plural forms and synonyms, covering 506 of the 871 scenes in the dataset.

\paragraph{Representative HSR and similarity.}
We represent any set of pixels, such as a spectral group, by its \emph{representative HSR}, the median reflectance over its pixels at each band.
We call two HSRs \emph{similar} when two conditions hold: their spectral angle~\cite{kruse1993spectral}, which compares spectral shape independently of magnitude, is at most $18^\circ$, and their magnitude ratio, the larger $L_2$ norm divided by the smaller, is below 1.6.
The second condition allows for moderate differences in HSR magnitude caused by residual shading and illumination effects on the same material.

\subsection{Framework: Library Construction}
\label{sec:semantic_to_hsr}

\paragraph{Text proposals.}
A pretrained vision--language model (VLM)~\cite{bai2025qwen25vltechnicalreport} proposes short noun phrases describing the objects visible in each scene, given an sRGB rendering of its HSR image under a D65 illuminant, as in CAVE~\cite{yasuma2010generalized}.

\paragraph{Promptable segmentation.}
For each phrase, a promptable segmentation model~\cite{carion2026sam} segments the matching regions in the same rendering, giving semantic masks (Fig.~\ref{fig:fig4_annot}(a)).
Because shadows often violate the shared-illumination assumption of reflectance estimation (Sec.~\ref{sec:calib}), we also segment shadows by prompting the model with `shadow' and subtract them from each semantic mask.

\paragraph{Spectral grouping.}
A semantic mask does not guarantee a single HSR: an object with one semantic label can consist of several materials (Fig.~\ref{fig:fig2_dataset_stats}(d)).
We therefore divide each semantic mask into one or more spectral groups (Fig.~\ref{fig:fig4_annot}(b)).
SLIC~\cite{achanta2012slic} first partitions the mask into superpixels on the sRGB rendering.
Agglomerative clustering~\cite{mullner2011modern} then groups the superpixels by spectral angle, and each group is split by magnitude, so that the superpixels of a spectral group have similar representative HSRs.

\paragraph{Verification and pseudo-material labels.}
\label{sec:annot_verify}
Automatic masks, labels, and groups can be wrong, so human annotators review all of them (Fig.~\ref{fig:fig4_annot}(c)).
They can refine masks using point or box prompts, keep, reject, or rename each proposed semantic mask, and exclude individual spectral groups.
Scenes in which no mask passes verification are not represented in the library.
During verification, annotators also assign each spectral group its pseudo-material label, such as concrete, plastic, or vegetation.
The label is \emph{pseudo} because it rests on visual inspection rather than physical material identification.
The 15 pseudo-material labels follow the composition level of a visual material taxonomy~\cite{beveridge2025hierarchical}, and a spectral group is marked \emph{undetermined} when its material cannot be judged from appearance (29\% of all spectral groups).

\subsection{Framework: Search and Comparison}
\label{sec:hsr_to_semantic}
The framework provides three operations.
Semantic-to-HSR search runs on the dataset, so a query is not limited to the semantic labels of the library, but its results are not human-verified.
HSR-to-semantic search and the comparison of spectral groups run on the verified library.

\begin{figure}[t]
  \centering
  \includegraphics[width=\linewidth]{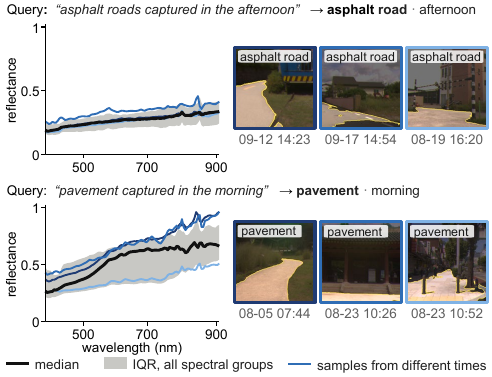}
  \caption{\textbf{Semantic-to-HSR search.}
  One query returns a distribution of HSRs.
  A text query is split into an object description and a metadata constraint, and the returned spectral groups form a distribution of HSRs, shown as the median and interquartile range with three spectral groups captured at different times.
  }
  \label{fig:fig5_sem2hsr_search}
    \vspace{-3mm}
\end{figure}

\begin{table*}[t]
  \centering
  \scriptsize
  \setlength{\tabcolsep}{1.6pt}
  \begin{tabular*}{\textwidth}{@{\extracolsep{\fill}}l*{12}{c}@{}}
    \toprule
     & \shortstack{\\grass} & \shortstack{\\bush} & \shortstack{\\tree} & \shortstack{\\road} & \shortstack{\\sidewalk} & \shortstack{\\pavement} & \shortstack{\\wall} & \shortstack{brick\\wall} & \shortstack{\\rock} & \shortstack{\\signboard} & \shortstack{\\window} & \shortstack{\\roof} \\
    \midrule
    Similar pairs & 65\% & 53\% & 49\% & 55\% & 38\% & 43\% & 28\% & 37\% & 38\% & 20\% & 22\% & 20\% \\
    Angle & 6.9$^\circ$ & 5.7$^\circ$ & 7.6$^\circ$ & 8.0$^\circ$ & 10.1$^\circ$ & 7.9$^\circ$ & 12.5$^\circ$ & 9.0$^\circ$ & 11.5$^\circ$ & 16.7$^\circ$ & 13.3$^\circ$ & 15.8$^\circ$ \\
    Magnitude & 1.37 & 1.54 & 1.54 & 1.47 & 1.72 & 1.67 & 1.95 & 2.07 & 1.74 & 1.97 & 2.12 & 2.07 \\
    Spectra & \tabspec{\includegraphics[width=0.46in]{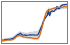}}
    & \tabspec{\includegraphics[width=0.46in]{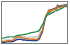}}
    & \tabspec{\includegraphics[width=0.46in]{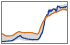}}
    & \tabspec{\includegraphics[width=0.46in]{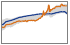}}
    & \tabspec{\includegraphics[width=0.46in]{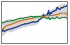}}
    & \tabspec{\includegraphics[width=0.46in]{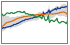}}
    & \tabspec{\includegraphics[width=0.46in]{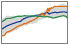}}
    & \tabspec{\includegraphics[width=0.46in]{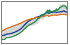}}
    & \tabspec{\includegraphics[width=0.46in]{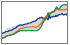}}
    & \tabspec{\includegraphics[width=0.46in]{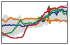}}
    & \tabspec{\includegraphics[width=0.46in]{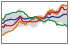}}
    & \tabspec{\includegraphics[width=0.46in]{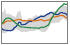}} \\[1pt]
    \bottomrule
  \end{tabular*}

    \caption{\textbf{Spectral variability within a semantic label.}
    For each semantic label, the proportion of similar pairs (Sec.~\ref{sec:hsr_to_semantic}), median spectral angle, and median magnitude ratio over pairs of its spectral groups from different scenes.
    Spectra: interquartile range of the label's HSRs (shaded) and representative HSRs of example spectral groups (lines).
    For `grass', 65\% of pairs are similar, compared with 19.5\% for pairs selected regardless of label; for `signboard' and `roof', the proportion is about 20\% each.}
  \label{tab:ana_within_label}
  \vspace{-3mm}
\end{table*}

\paragraph{Semantic-to-HSR search.}
A query is an open-vocabulary text describing objects, optionally with capture conditions such as time of day, sky condition, and environment type.
A large language model (LLM)~\cite{yang2025qwen3} splits it into an object description and metadata constraints; the constraints select the scenes, and the description replaces the VLM proposals in the mask and grouping steps of Sec.~\ref{sec:semantic_to_hsr}, which return the matching spectral groups and their HSRs.
In Fig.~\ref{fig:fig5_sem2hsr_search}, for example, the query ``asphalt roads captured in the afternoon'' is split into the object description (asphalt road) and the metadata constraint (afternoon), and the returned spectral groups form a distribution of HSRs.

\begin{figure}[t]
  \centering
  \includegraphics[width=\linewidth]{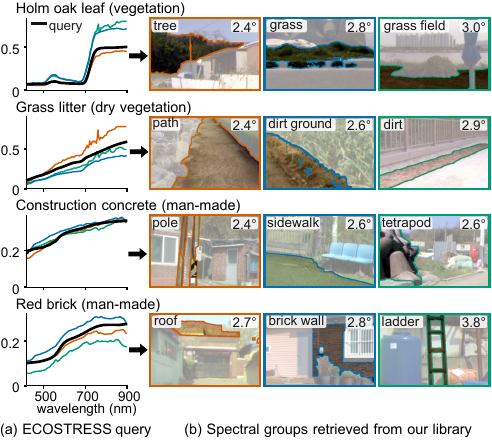}
  \caption{\textbf{HSR-to-semantic search.}
  One spectrum retrieves spectral groups of several labels. (a) Four ECOSTRESS~\cite{meerdink2019ecostress} records as queries (black). (b) For each query, three spectral groups retrieved from our semantic--HSR library, sorted by spectral angle to the query (top right); each is outlined in its scene with its label, and its HSR is drawn in the outline color in (a).
  }
  \label{fig:fig6_hsr2semantic_search}
  \vspace{-3mm}
\end{figure}

\begin{figure*}[t]
  \centering
  \includegraphics[width=\textwidth]{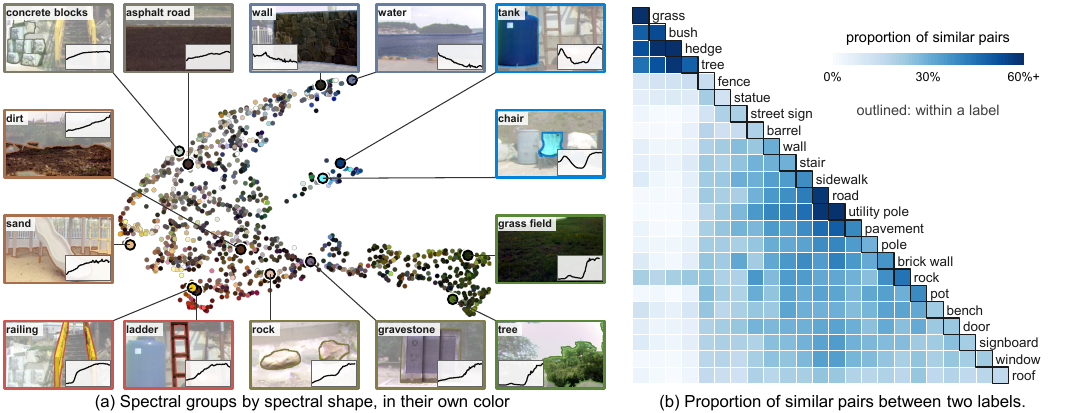}
    \caption{\textbf{Spectral structure of semantic labels.}
    HSRs separate blocks of semantic labels that share a material, not individual semantic labels.
    (a)~UMAP~\cite{mcinnes2018umap} embedding of the spectral groups by spectral shape, computed without semantic labels; each point has the color of its spectral group.
    (b)~Proportion of similar pairs between semantic labels (outlined: within a label).
    }
  \label{fig:ana_label}
  \vspace{-3mm}
\end{figure*}

\paragraph{HSR-to-semantic search.}
The query is an HSR, such as an external spectrum or the HSR of a pixel or an area in any HSR image.
It is compared with the representative HSR of every spectral group in the library over the bands valid for both (Sec.~\ref{sec:dataset}).
The search returns the spectral groups whose representative HSRs are similar to the query (Sec.~\ref{sec:library_spec}), ranked by spectral angle, each with its semantic label and mask.

In Fig.~\ref{fig:fig6_hsr2semantic_search}, ECOSTRESS~\cite{meerdink2019ecostress} records serve as queries: the leaf query retrieves trees and grass, whereas the grass-litter query retrieves dirt and a path rather than vegetation.

\paragraph{Comparison of spectral groups.}
We compare spectral groups selected by semantic or pseudo-material label using all pairs between two sets or within one set.
Only pairs from different scenes are included to avoid comparing groups from the same physical surface within a scene.
The \emph{proportion of similar pairs} is the fraction of these pairs whose representative HSRs are similar.

%% file: sec/5_analysis.tex
\section{Semantic--HSR Analysis}
\label{sec:analysis}
We use the 1,884 spectral groups of our semantic--HSR library to measure how much a semantic label and an HSR tell about each other. Our measure is the proportion of similar pairs (Sec.~\ref{sec:hsr_to_semantic}): how often two spectral groups from different scenes have similar HSRs. For two arbitrary spectral groups, it is 19.5\%; a higher value among spectral groups that share a semantic label means that the semantic label carries spectral information. We find that semantic labels and HSRs are tied through material. A semantic label narrows down the HSR mainly when it names a single material (Sec.~\ref{sec:ana_label_to_hsr}), an HSR identifies a set of semantic labels that share a material rather than one semantic label (Sec.~\ref{sec:ana_hsr_to_label}), and for materials such as plastic, metal, and glass neither the semantic label nor the pseudo-material predicts the HSR (Sec.~\ref{sec:ana_material}). 
Our library provides the measured HSRs for such cases, and we show two applications (Sec.~\ref{sec:ana_enables}).

\subsection{From a Semantic Label to Its HSR}
\label{sec:ana_label_to_hsr}
 
A semantic label narrows down the HSR mainly when it names a single material.
Two `grass' spectral groups from different scenes have similar HSRs 65\% of the time, and two `road' spectral groups 55\% of the time, about three times the 19.5\% of arbitrary pairs (Tab.~\ref{tab:ana_within_label}): for these, the semantic label largely determines the HSR.
For `signboard' and `roof', the proportion is 20\%, no higher than for arbitrary pairs: knowing the semantic label does not narrow down the HSR.
The difference lies in what the semantic label names.
All `grass' spectral groups carry the pseudo-material vegetation, and 93\% of the `road' spectral groups carry asphalt, whereas a signboard or a roof is named by its use and can be built and painted in many ways.
Semantic-to-HSR search (Fig.~\ref{fig:fig5_sem2hsr_search}) therefore yields a usable reference HSR for the former, but not for the latter.

\subsection{From an HSR to Its Semantic Labels}
\label{sec:ana_hsr_to_label}
 
An HSR identifies semantic labels that share a material, not a single semantic label.
Fig.~\ref{fig:ana_label}(b) shows the proportion of similar pairs between two semantic labels.
The semantic labels form two blocks: vegetation (`grass', `bush', `hedge', and `tree') and paved surfaces (`sidewalk', `road', and `pavement').
Within a block, the HSR cannot tell the semantic labels apart: a `sidewalk' spectral group is similar to a `road' spectral group (42\%) as often as to another `sidewalk' spectral group (38\%).
Between the blocks, the HSR does tell them apart: a vegetation spectral group and a paved-surface spectral group are similar only 3\% of the time, far below the 19.5\% of arbitrary pairs.
HSR-to-semantic search therefore returns several candidate semantic labels rather than one (Fig.~\ref{fig:fig6_hsr2semantic_search}).

\begin{figure*}[t]
  \centering
  \includegraphics[width=\textwidth]{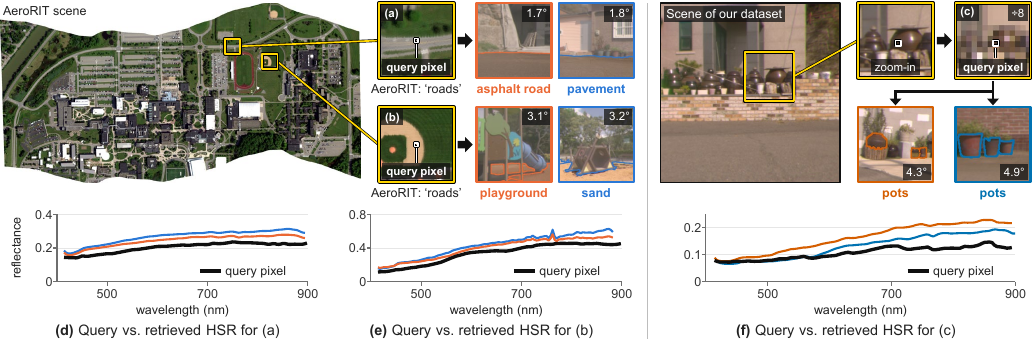}
  \caption{\textbf{Retrieval from a low-resolution pixel.}
  A single low-resolution pixel retrieves plausible semantic labels from our semantic--HSR library, in a remote-sensing scene and in our own dataset.
  (a),\,(b)~Query pixels (white squares) in the AeroRIT scene~\cite{rangnekar2020aerorit} and their two nearest spectral groups, with semantic labels and spectral angles; AeroRIT labels both pixels `roads', whereas the retrieved spectral groups separate an asphalt road from a playground.
  (c)~Query pixel of one of our scenes downsampled by 8 and two of its nearest spectral groups.
  (d)--(f)~HSRs of the query pixels (black) and the retrieved spectral groups.}
  \label{fig:ana_lowres}
  \vspace{-3mm}
\end{figure*}

\subsection{What Explains the Relation}
\label{sec:ana_material}
 
\begin{figure}[t]
  \centering
  \includegraphics[width=\columnwidth]{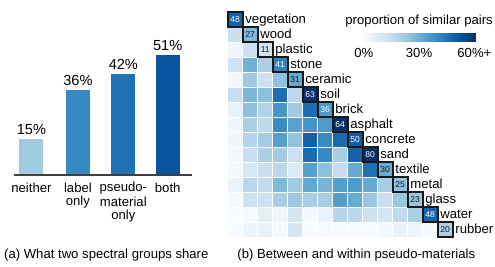}
  \caption{\textbf{Pseudo-materials and HSR.}
  A shared pseudo-material makes two spectral groups similar as often as a shared semantic label, but for pseudo-materials such as plastic or metal it says little about the HSR.
  Both panels show the proportion of similar pairs (19.5\% for two arbitrary spectral groups).
  (a)~Pairs that share neither the semantic label nor the pseudo-material, only one of them, or both.
  (b)~Between two pseudo-materials (outlined: within a pseudo-material).
  }
  \label{fig:fig7_ana_material}
  
  \vspace{-5mm}
\end{figure}

A shared pseudo-material makes HSRs similar as often as a shared semantic label does.
We test this with the pseudo-material label of each spectral group, which we use as a proxy for its material (Sec.~\ref{sec:semantic_to_hsr}).
Fig.~\ref{fig:fig7_ana_material}(a) sorts the pairs by what the two spectral groups share.
Pairs that share neither the semantic label nor the pseudo-material are similar 15\% of the time.
Sharing only the semantic label raises this to 36\%, and sharing only the pseudo-material to 42\%: two spectral groups of one pseudo-material under different semantic labels are as alike as two spectral groups of one semantic label.
The embedding in Fig.~\ref{fig:ana_label}(a) agrees: vegetation forms a separate branch, whereas stone, soil, sand, and asphalt lie in one continuous region.
 
For plastic, metal, and glass surfaces, even the pseudo-material does not predict the HSR.
Fig.~\ref{fig:fig7_ana_material}(b) shows the proportion within each pseudo-material on its diagonal.
It is high for sand (80\%), asphalt (64\%), and concrete (50\%).
For metal (25\%), glass (23\%), and plastic (11\%), it is close to or below the 19.5\% of arbitrary pairs: knowing that two spectral groups are both plastic does not make their HSRs alike, plausibly because the HSR follows the pigment and coating rather than the material.
Even pairs that share both the semantic label and the pseudo-material are similar only 51\% of the time (Fig.~\ref{fig:fig7_ana_material}(a)).
The HSR of such surfaces has to be measured rather than inferred from a semantic label or a pseudo-material, and our library stores it for every spectral group.
Laboratory libraries cover few such materials: only 45 of the 1,947 ECOSTRESS~\cite{meerdink2019ecostress} records in our spectral range are man-made, and none is plastic or textile (see the supplementary material for a comparison of our spectral groups with their nearest ECOSTRESS records).
 
\subsection{What the Library Enables}
\label{sec:ana_enables}

\paragraph{Retrieval from a low-resolution pixel.}
\label{sec:ana_resolution}
For small or distant objects, the low spatial resolution of an image limits shape and texture cues, while the HSR of an individual pixel still provides spectral information.
Remote sensing is a typical case.
In Fig.~\ref{fig:ana_lowres}, we take the airborne AeroRIT scene~\cite{rangnekar2020aerorit}, which is not part of our dataset, resample its reflectance to our bands, average $8\times8$ pixels into a single 3.2\,m pixel, and use its HSR as a query for HSR-to-semantic search.
AeroRIT labels both query pixels as `roads'.
The one on a road retrieves spectral groups with the semantic labels `asphalt road' and `pavement', whereas the one on a baseball infield retrieves `playground' and `sand' (Fig.~\ref{fig:ana_lowres}(d),\,(e)).
Although our semantic--HSR library was built from ground-level captures with a different sensor, it separates two surfaces that share one AeroRIT label and returns candidate semantic labels with examples from real scenes.
The same holds within our dataset: after we downsample one of our scenes by 8, a single pixel on a dark pot retrieves two spectral groups labeled `pots' (Fig.~\ref{fig:ana_lowres}(c),\,(f)).

\begin{figure}[t]
  \centering
  \includegraphics[width=\columnwidth]{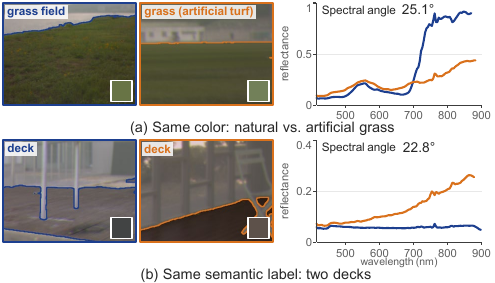}
  \caption{\textbf{Surfaces that share a color or a semantic label.}
    Neither the sRGB color nor the semantic label determines the HSR.
    (a)~A grass field and artificial turf have nearly the same sRGB colors (squares) but differ by $25.1^\circ$ in spectral angle.
    (b)~Two decks differ by $22.8^\circ$.
    Left: semantic masks (outlined); right: their HSRs.
  }
  \label{fig:fig10_ana_similarsRGB}
  \vspace{-5mm}
\end{figure}

\paragraph{Beyond sRGB and semantic labels.}
Surfaces that look alike in sRGB can still have different HSRs.
In Fig.~\ref{fig:fig10_ana_similarsRGB}(a), a grass field and artificial turf have nearly the same sRGB color, yet differ by $25.1^\circ$ in spectral angle: the HSR of the grass field rises steeply at 700\,nm, whereas that of the turf rises gradually.
A shared semantic label does not determine the HSR either (Sec.~\ref{sec:ana_label_to_hsr}).
The two decks in Fig.~\ref{fig:fig10_ana_similarsRGB}(b), both segmented with the prompt `deck', differ by $22.8^\circ$.
In both cases, the HSR separates surfaces that the sRGB color or the semantic label alone does not.

%% file: sec/7_conclusion.tex
\section{Conclusion}
\label{sec:conclusion}

We introduced an HSR dataset of in-the-wild outdoor scenes, a framework that links text and HSR in both directions, and a semantic--HSR library of 1,884 spectral groups built from them.
The library reveals a many-to-many relationship between semantic labels and HSRs, closely tied to material.
Sharing a semantic label or a pseudo-material label makes two spectral groups about twice as likely to have similar HSRs as two arbitrary ones, yet half of the pairs that share both still differ. For plastic, metal, and glass, the labels provide little information about HSR similarity, highlighting the value of in-scene spectral measurements.
Our study has three limitations: reflectance is estimated with a single illumination spectrum per scene, the spectral range is limited to 400--900\,nm, and pseudo-material labels rest on visual inspection.
Future directions include per-region illumination estimation, extension to the short-wave infrared, where many materials have distinctive absorption features, and physical verification of materials.

%% file: sec_supp/A_acquisition.tex
\section{Dataset Acquisition}
\label{sec:supp_acquisition}

\begin{figure*}[!t]
  \centering
  \includegraphics[width=\linewidth]{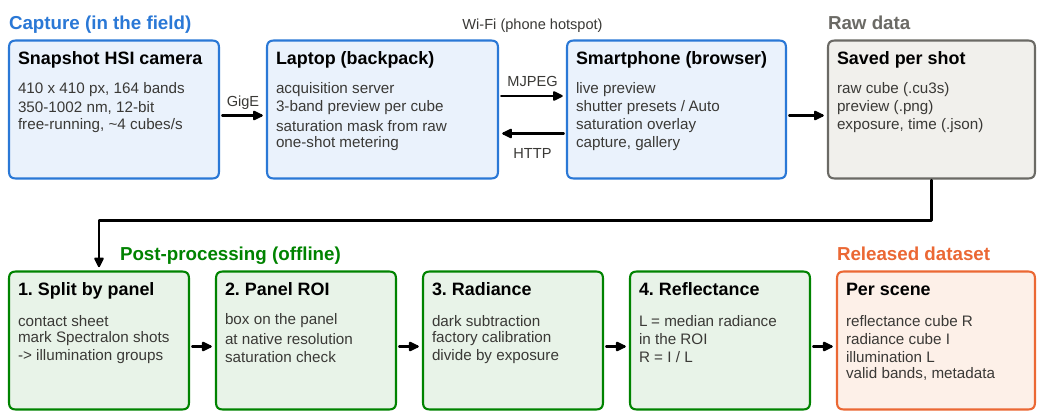}
  \caption{\textbf{Acquisition and post-processing.}
  \emph{Top}: in the field, the camera streams raw cubes to a laptop, which serves a live preview to a smartphone and stores a raw cube for each shot.
  \emph{Bottom}: offline, each capture session is divided into illumination groups by its Spectralon shots, and each scene is converted to radiance \(I\) and then to HSR \(R\) with the illumination spectrum \(L\) of its group.}
  \label{fig:supp_pipeline}
\end{figure*}

This section details the portable acquisition platform and the capture protocol summarized in Sec.~3 of the main paper, and the conversion of each raw measurement into the hyperspectral radiance image \(I\), the illumination spectrum \(L\), and the HSR image \(R\).
Fig.~\ref{fig:supp_pipeline} gives an overview.

\subsection{Portable Acquisition Platform}
\label{sec:supp_platform}

\paragraph{Hardware.}
The platform is built around a Cubert X20 snapshot hyperspectral camera~\cite{cubert_x20} (Fig.~3(a,b) of the main paper; Tab.~\ref{tab:supp_platform}).
A snapshot camera records a full spectral cube in a single exposure, so it tolerates handheld capture and moving scene content such as foliage and water.
The camera is mounted on a handheld rig together with a smartphone and is connected by Gigabit Ethernet to a laptop carried in a backpack.
The laptop runs the vendor SDK and our acquisition server; the smartphone only displays the preview and sends commands, so the operator can frame, expose, and capture with one hand while walking.

\begin{table}[t]
  \centering
  \small
  \setlength{\tabcolsep}{4pt}
  \begin{tabular}{@{}ll@{}}
    \toprule
    Camera            & Cubert ULTRIS X20 (snapshot) \\
    Native cube       & \(410\times410\) px, 164 bands, 12-bit \\
    Native range      & 350--1002\,nm, 4\,nm sampling \\
    Released range    & 125 bands, 400--900\,nm \\
    Acquisition       & free-running, about 4 cubes/s \\
    Exposure time     & 1--1000\,ms, set per shot \\
    Live preview      & three bands (650/550/470\,nm) \\
    Control           & smartphone browser over Wi-Fi \\
    References        & Spectralon (per site), dark (lens cap) \\
    \bottomrule
  \end{tabular}
  \caption{\textbf{Acquisition platform.}
  The released range excludes the bands at both ends of the native range, where the sensor response is low (Fig.~\ref{fig:supp_conversion}(c)).}
  \label{tab:supp_platform}
\end{table}

\paragraph{Acquisition server.}
The camera runs free, and the server keeps the most recent raw cube.
For each cube, the server renders a preview image, computes a saturation mask from the raw counts, and streams the preview to the smartphone.
Cube reconstruction limits the rate to about four cubes per second regardless of the exposure time, which suffices for framing.
When the operator captures, the server writes the raw cube of the current frame to disk in a background thread, so that the preview does not stall, together with the preview image and a sidecar file holding the exposure time and capture time of the shot.
Raw cubes are stored without processing; all radiometric conversion is deferred to post-processing (Sec.~\ref{sec:supp_radiance}).

\paragraph{Smartphone application.}
No network infrastructure is available outdoors, so the smartphone provides a Wi-Fi hotspot that the laptop joins.
The server displays a QR code that opens the application in the browser of the smartphone, so no application has to be installed.
The application (Fig.~3(d) of the main paper) shows the live preview, the current exposure time and frame rate, exposure presets, the saturation overlay (Sec.~\ref{sec:supp_exposure}), a capture button, and a gallery of the shots taken so far.
The smartphone also supplies the capture time.
A button of a handheld game controller is mapped to the same capture command for cases in which touching the screen would shake the rig.
If the camera stops delivering frames, the server reopens it automatically and continues the shot numbering, so a capture session survives connection drops.

\subsection{Live Preview and Exposure Control}
\label{sec:supp_exposure}

Exposure is the main risk of outdoor hyperspectral capture: a saturated band cannot be recovered, and the Spectralon target is by construction the brightest diffuse surface at a site.
The application therefore shows the state of the sensor directly.

\begin{figure}[!t]
  \centering
  \includegraphics[width=\linewidth]{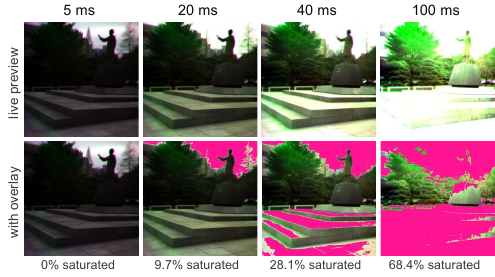}
 \caption{\textbf{Saturation overlay.}
  A test scene captured at four exposure times.
  \emph{Top}: the live preview.
  \emph{Bottom}: the overlay marks the pixels whose raw counts reach the threshold of 4000 (sensor limit 4095) in any displayed band; below each image, the fraction of saturated pixels.}
  \label{fig:supp_saturation}
\end{figure}

\paragraph{Preview.}
The preview is a pseudo-RGB image formed from the bands of the raw cube nearest to 650, 550, and 470\,nm; a single band can be shown instead.
Each band is stretched between its 1st and 99th percentiles in every frame, which keeps both dark and bright scenes visible.
As a consequence, white in the preview means the brightest region of the frame, not a saturated one.
In the top row of Fig.~\ref{fig:supp_saturation}, the sky is rendered white at 5\,ms, where no pixel is saturated, exactly as at 20\,ms, where a tenth of the image is.
The preview alone thus cannot distinguish a well-exposed bright region from a saturated one.

\paragraph{Saturation overlay.}
We therefore test the \emph{raw counts} of the displayed bands against a threshold close to the 12-bit sensor limit (4000 of 4095) and paint the pixels at or above it in pink (Fig.~\ref{fig:supp_saturation}, bottom).
The application also reports the maximum raw count of the frame, so that the operator can see how much headroom remains before any pixel is saturated.
The overlay is applied only to the stream sent to the smartphone; the stored cube and preview image never contain it.

\paragraph{Exposure time.}
The exposure time is chosen from presets (2--500\,ms) or entered directly.
A one-shot metering function is also available: it adjusts the exposure time until the 99.5th percentile of the raw counts in the displayed bands reaches 80\% of the saturation threshold, and then holds that value.
Metering is deliberately not continuous, so the exposure cannot change between framing and capture.
The exposure time of every shot is stored with it.
Because radiance is normalized by the exposure time (Sec.~\ref{sec:supp_radiance}), the Spectralon target and the scenes do not have to share an exposure; the target is typically captured with its own exposure, bright but not saturated.

\subsection{Capture Protocol}
\label{sec:supp_protocol}

A capture session covers one outing and is stored as one folder of consecutively numbered shots.
At each site of a session, we proceed as follows (Sec.~3 of the main paper).
\begin{enumerate}
  \item \textbf{Spectralon.}
  We place the Spectralon target on the ground under illumination representative of the site, so that neither the operator nor nearby structures shade it, and capture it.
  The target does not need to fill the field of view (Sec.~\ref{sec:supp_split}); we check with the saturation overlay that it is not saturated and lower the exposure time if it is.
  \item \textbf{Scenes.}
  We remove the target and capture the scenes of the site, adjusting the exposure time of each scene with the saturation overlay.
  \item \textbf{Repetition.}
  We capture the target again when moving to a new site, after a substantial time interval, or whenever the illumination visibly changes, for example when clouds cover the sun.
\end{enumerate}
The capture time and exposure time of every shot are recorded automatically; the sky condition and environment type in the capture metadata are annotated manually.
In total, the processed sessions contain 1,554 shots, of which 139 are Spectralon measurements that open an illumination group (1 to 17 per session, median 6).
A scene is captured a median of 2.0 minutes after the Spectralon measurement it is paired with, and 90\% of the scenes within 14 minutes.

\subsection{From Raw Counts to Radiance}
\label{sec:supp_radiance}

The camera stores raw sensor counts.
We convert each raw cube to spectral radiance with the vendor SDK, using the factory radiometric calibration of our camera and a dark reference captured with the lens cap on.
For pixel \(\mathbf{x}\) and wavelength \(\lambda\),
\begin{equation}
  I(\mathbf{x},\lambda) = k(\mathbf{x},\lambda)\,
  \frac{D(\mathbf{x},\lambda)-D_{\mathrm{dark}}(\mathbf{x},\lambda)}{t},
  \label{eq:supp_radiance}
\end{equation}
where \(D\) is the raw count, \(D_{\mathrm{dark}}\) the dark reference, \(t\) the exposure time of the shot, and \(k\) the factory calibration.
Two properties of \(I\) matter for the dataset.
First, \(I\) is in physical units and is released as the hyperspectral radiance image of each scene.
Second, \(I\) is normalized by the exposure time, so the radiances of shots with different exposure times are directly comparable.
We therefore compute the HSR from radiance (Sec.~\ref{sec:supp_reflectance}).

\begin{figure}[!t]
  \centering
  \includegraphics[width=\linewidth]{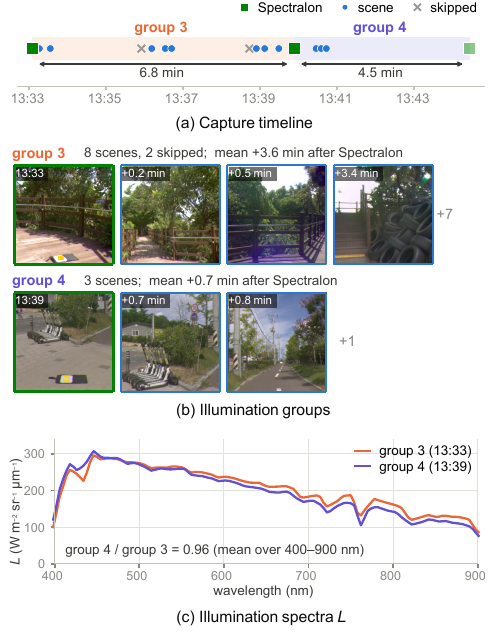}
  \caption{\textbf{Illumination groups.}
  Two consecutive groups of one capture session. (a) Capture time of every shot and the time between consecutive Spectralon measurements. (b) Each group starts with a Spectralon shot (green; yellow box: reference region) and contains the scenes captured until the next Spectralon shot (blue), shown as sRGB renderings with the time after the Spectralon shot. (c) Illumination spectra $L$ of the two groups.}
  \label{fig:supp_split}
\end{figure}

\subsection{Pairing Scenes with Spectralon Measurements}
\label{sec:supp_split}

\begin{figure*}[!t]
  \centering
  \includegraphics[width=\linewidth]{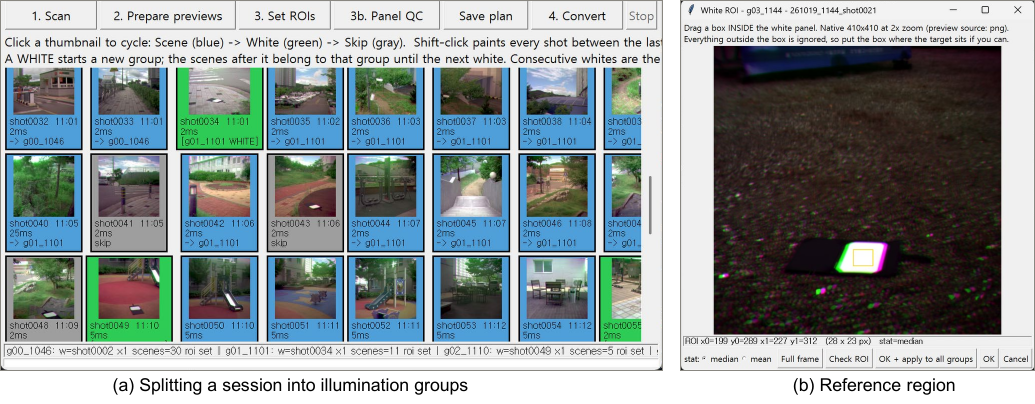}
  \caption{\textbf{Post-processing tool.}
  (a): contact sheet of a session; clicking a shot marks it as a Spectralon shot (green), and each scene (blue) shows the group it falls into.
  (b): selection of the reference region on the target at native resolution.}
  \label{fig:supp_gui}
\end{figure*}

A session folder interleaves Spectralon shots and scene shots, and the illumination changes within a session.
In one session, the level of the illumination spectrum varies by a factor of 5.5 across 13 Spectralon measurements taken within 46 minutes under an overcast sky.
Each scene must therefore be paired with the Spectralon measurement that shares its illumination, which we do with a dedicated tool (Fig.~\ref{fig:supp_gui}).

\paragraph{Illumination groups.}
The tool shows all shots of a session in capture order as a contact sheet, and the annotator marks the shots that show the Spectralon target.
A marked shot opens an \emph{illumination group}, and the scenes captured after it belong to that group until the next marked shot (Fig.~\ref{fig:supp_split}).
Consecutive Spectralon shots form a single group, and unusable shots can be marked to be skipped.
The grouping is saved as a text file next to the raw data, which are never moved or modified, so the pairing of every scene with its Spectralon measurement remains inspectable and can be revised.
We mark the Spectralon shots by hand because automatic detection was unreliable on our data.

\paragraph{Reference region.}
In the field, the reference target covers a small part of the image (Fig.~\ref{fig:supp_gui}(a)).
For each group, the annotator draws a box inside the target on an enlarged view at native resolution (Fig.~\ref{fig:supp_gui}, (b)).
The illumination spectrum of the group is the median radiance over this box at each band,
\begin{equation}
  L(\lambda) = \operatorname*{median}_{\mathbf{x}\in\Omega}\; I_{\mathrm{S}}(\mathbf{x},\lambda),
  \label{eq:supp_illum}
\end{equation}
where \(I_{\mathrm{S}}\) is the radiance image of the Spectralon shot and \(\Omega\) the box.
The median makes \(L\) robust to noise on the target and to pixels at its border.
\(L\) is released with every scene of the group, in the same units as \(I\).

\subsection{Reflectance Estimation and Valid Bands}
\label{sec:supp_reflectance}

\begin{figure}[!t]
  \centering
  \includegraphics[width=\linewidth]{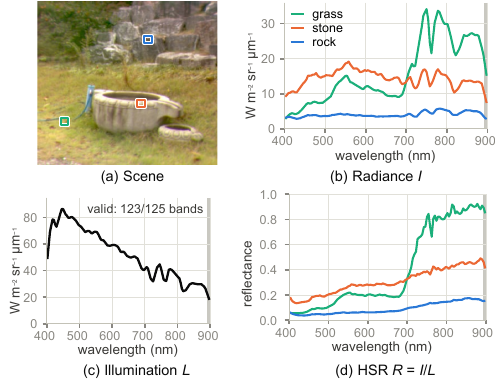}
  \caption{\textbf{From radiance to HSR.}
  (a)~A scene with three marked regions.
  (b)~Their radiance \(I\).
  (c)~Illumination spectrum \(L\) of the group, measured on the Spectralon target.
  (d)~HSR \(R=I/L\). Gray: bands that are not valid for this illumination group, where the raw Spectralon signal lies outside 10--98\% of the sensor range (Sec.~\ref{sec:supp_reflectance}).}
  \label{fig:supp_conversion}
\end{figure}

The HSR of a scene is its radiance divided by the illumination spectrum of its group (Eq.~(1) of the main paper),
\begin{equation}
  R(\mathbf{x},\lambda) = \frac{I(\mathbf{x},\lambda)}{L(\lambda)},
  \label{eq:supp_reflectance}
\end{equation}
as illustrated in Fig.~\ref{fig:supp_conversion}.
Since both terms are radiances, the exposure times of the scene and of the Spectralon shot cancel through Eq.~\eqref{eq:supp_radiance}.
We treat the Spectralon target as an ideal diffuse reflector.

\paragraph{Valid bands.}
Where the Spectralon signal is low, the normalization amplifies noise, and where it is saturated, \(L\) is underestimated.
For each group, we therefore examine the raw counts inside the reference region and mark a band as valid when its signal lies between 10\% and 98\% of the sensor range and fewer than 2\% of the pixels in the region are at the sensor limit.
The valid bands are recorded in the capture metadata of every scene of the group.
The signal falls off toward both ends of the native range, which is why the dataset is restricted to the 125 bands between 400 and 900\,nm.
Within this range, a few bands at the ends can still be invalid for a given capture; in Fig.~\ref{fig:supp_conversion}(c), 123 of the 125 bands are valid.

%% file: sec_supp/B_specification.tex
\section{Dataset Specification}
\label{sec:supp_spec}
 
This section specifies the released data of each scene (Sec.~3 of the main paper) and of the semantic--HSR library (Sec.~4.1 of the main paper).
 
\subsection{Scene Data}
\label{sec:supp_spec_scene}
 
\paragraph{Directory structure.}
The release follows the capture hierarchy of Sec.~\ref{sec:supp_split}.
A session is divided into illumination groups, each of which holds one Spectralon shot and the scenes captured after it:
\begin{footnotesize}
\begin{verbatim}
<session>/<group>/
  references/       L, wavelengths, valid bands,
                    Spectralon and dark shots
  reflectance_cube/ R of each scene
  radiance_cube/    I of each scene
  metadata/         metadata of each scene
  manifest.json     reference region, exposures
\end{verbatim}
\end{footnotesize}
The files of a group are shared by all of its scenes, and each scene has its own \(R\), \(I\), and metadata file (\cref{tab:supp_format}).
The radiance images are distributed as a separate archive, since they are about twice the size of the HSR images.
 
\paragraph{Data format.}
\(R\) is stored as unsigned 16-bit integers scaled by \(10^4\), \ie, a value of 10,000 corresponds to the Spectralon target.
This preserves a step of \(10^{-4}\) as well as values above 1, such as those of the sky or of specular highlights; \(R\) is not clipped.
\(I\) and \(L\) are stored as 32-bit floats in \(\mathrm{W\,m^{-2}\,sr^{-1}\,nm^{-1}}\).
\(L\) is the median radiance over the reference region of the Spectralon shot of the group (Sec.~\ref{sec:supp_split}), and every \(R\) of the group is \(I/L\) (Sec.~\ref{sec:supp_reflectance}).
All cubes have 125 bands with centers from 402 to 898\,nm at 4\,nm intervals, identical for every scene.
The valid bands are stored per group as a binary vector: a band is valid when the raw Spectralon signal lies between 10\% and 98\% of the sensor range and fewer than 2\% of the pixels in the reference region are saturated.
 
\paragraph{Capture metadata.}
The metadata file of a scene records its exposure time and capture time.
The capture time is the local time of the camera file at minute resolution.
The sky condition and environment type are assigned per session, or per group where a session spans several environments, and are released as a table with one row per scene.
 
\paragraph{sRGB rendering.}
Each scene comes with an sRGB rendering of \(R\), which is also the image shown to the VLM and the segmentation model (Sec.~\ref{sec:supp_annotation}) and the image shown in the main paper.
\(R\) is integrated with the CIE 1931 2\(^\circ\) color-matching functions under the D65 illuminant, scaled so that the brightest pixel has \(Y=1\), converted from XYZ to linear sRGB, and encoded with the sRGB transfer curve.
 
\begin{table}[t]
  \centering
  \small
  \setlength{\tabcolsep}{4pt}
  \begin{tabular}{@{}lll@{}}
    \toprule
    Field & Type & Description \\
    \midrule
    \(R\)                & uint16  & HSR image \(\times10^4\), \(410\times410\times125\) \\
    \(I\)                & float32 & radiance image, \(410\times410\times125\) \\
    \(L\)                & float32 & illumination spectrum, 125 \\
    wavelengths          & float32 & band centers (nm), 125 \\
    valid bands          & bool    & per band, 125 \\
    exposure time        & float   & ms \\
    capture time         & string  & local time \\
    sky condition        & string  & sunny / cloudy / rainy / dusk \\
    environment type     & string  & urban / coast / park \& forest / \\
                         &         & campus / heritage / rural \\
    sRGB rendering       & uint8   & \(410\times410\times3\), CIE 1931, D65 \\
    \bottomrule
  \end{tabular}
  \caption{\textbf{Released data and capture metadata of a scene.} \(L\), wavelengths, and valid bands are shared by the scenes of an illumination group.}
  \label{tab:supp_format}
\end{table}
 
\subsection{Semantic--HSR Library}
\label{sec:supp_spec_library}
 
Each library entry is one verified spectral group.
The entries of an illumination group are stored as the rows of one table, together with the masks and the sRGB rendering of its scenes.
An entry holds:
\begin{itemize}
  \item \textbf{Scene reference}: identifiers of the illumination group and the scene, from which \(R\), \(I\), and \(L\) are found.
  \item \textbf{Spectral group mask}: a binary \(410\times410\) image of the pixels of the group.
  \item \textbf{Semantic mask}: the union of the spectral group masks that come from the same text prompt in the scene, after shadow removal.
  \item \textbf{Semantic label}: the open-vocabulary noun phrase after verification (Sec.~\ref{sec:supp_ann_verify}), together with the phrase proposed by the VLM.
  \item \textbf{Pseudo-material label}: one of the categories of \cref{tab:supp_taxonomy}, and whether it was set by an annotator or read from the words of the label.
  \item \textbf{Representative HSR}: the median reflectance over the pixels of the group at each of the 125 bands, as a fraction of the Spectralon target (Sec.~4.1 of the main paper).
  \item \textbf{Grouping and capture information}: the spectral sub-group and, for a split, the level group (Sec.~\ref{sec:supp_ann_group}); the numbers of pixels and superpixels; the exposure time, capture time, and sky condition.
\end{itemize}
The released library holds 1,884 spectral groups of 1,509 semantic masks in 506 scenes, with 188 semantic labels.
 

%% file: sec_supp/C_annotation.tex
\section{Annotation Pipeline}
\label{sec:supp_annotation}
 
This section details each step of the library construction of Sec.~4.2 of the main paper and the guideline given to the annotators.
Every step runs on the sRGB rendering of \(R\) (CIE 1931 color-matching functions, D65), which is also the image shown in the main paper; spectral grouping then works on \(R\) itself.
\Cref{tab:supp_models} lists the models.
 
\begin{table}[t]
  \centering
  \footnotesize
  \setlength{\tabcolsep}{3pt}
  \begin{tabular}{@{}lll@{}}
    \toprule
    Role & Model & Setting \\
    \midrule
    Text proposal       & Qwen2.5-VL-3B~\cite{bai2025qwen25vltechnicalreport} & greedy, 15 phrases \\
    Segmentation        & SAM~3~\cite{carion2026sam}  & score \(\geq\)0.5, top 8 \\
    Shadow removal      & SAM~3~\cite{carion2026sam}  & `shadow', score \(\geq\)0.5 \\
    Query decomposition & Qwen3-8B~\cite{yang2025qwen3} & greedy, 5 examples \\
    \bottomrule
  \end{tabular}
  \caption{\textbf{Models of the pipeline.} The query decomposition serves the semantic-to-HSR search (Sec.~4.3 of the main paper).}
  \label{tab:supp_models}
\end{table}
 
\subsection{Text Proposals}
\label{sec:supp_ann_text}
 
The VLM receives the sRGB image of a scene with the following prompt:
\begin{quote}
\small\ttfamily
Look at this outdoor image. List the visible objects, surfaces, and scene elements that form identifiable regions in the image.
Include a visible part of an object when it forms a distinct region.
Use a specific material name only when it is visually clear; otherwise use a general name.
Do not list synonyms or singular/plural variants for the same region.
Do not invent items to reach a target count.
Do not describe colors, lighting, location, season, or the overall scene.
Output one short English noun phrase per line (1--3 words).
No numbering, category labels, punctuation, or explanations.
Output only as many lines as the image supports, up to 15.
\end{quote}
The answer is split into phrases, lower-cased, and stripped of articles and of leading color or size modifiers (\eg, `red car' becomes `car', while `traffic light' is kept).
Generic words, such as `background' or `object', are discarded, and so is every phrase whose head noun is `shadow' or `shade': a shadow is removed from the masks (Sec.~\ref{sec:supp_ann_seg}), never labeled.
At most 15 phrases are kept per scene; each becomes one text prompt of the segmentation model and the initial semantic label of its mask.
 
\paragraph{From phrases to semantic labels.}
The labels remain open-vocabulary noun phrases.
After verification (Sec.~\ref{sec:supp_ann_verify}), plural forms are merged into the singular (\eg, `trees' into `tree'), and 25 rules merge typos and synonyms (\eg, `streetlight' and `lamp post' into `street light', `statue' into `sculpture').
Modifiers are kept, so `brick wall', `stone wall', and `wall' remain distinct labels.
This yields the 188 semantic labels of the library.
 
\subsection{Promptable Segmentation and Shadow Removal}
\label{sec:supp_ann_seg}
 
For each phrase, SAM~3~\cite{carion2026sam} keeps the instances with a score of at least 0.5, up to eight, and merges them into one semantic mask.
The same model is prompted with `shadow' at the same threshold, and the union of all its instances is removed from every semantic mask of the scene before spectral grouping.
The annotator can correct this shadow mask by clicks during verification, \eg, add a shadow that the text prompt missed (\cref{fig:supp_shadow}(a)).
Shadow pixels were removed from 139 of the 1,509 semantic masks of the library, in 130 of its 506 scenes.
 
\subsection{Spectral Grouping}
\label{sec:supp_ann_group}
 
\Cref{tab:supp_grouping} lists the parameters.
\paragraph{Superpixels.} Each connected component of a semantic mask, of at least 20 pixels, is over-segmented by SLIC~\cite{achanta2012slic} on the sRGB image into superpixels of about 40 pixels; superpixels smaller than 5 pixels are discarded.
The representative HSR of a superpixel is the median of \(R\) over its pixels at each band, which suppresses noisy and specular pixels.
\paragraph{Stage 1: spectral shape.} The superpixels of a mask are clustered by agglomerative clustering with average linkage on the cosine distance between their spectra, computed on the valid bands of the capture.
The clustering stops at a distance of 0.05, which corresponds to a spectral angle of 18.2\(^\circ\).
A cluster smaller than \(\max(100, 0.01\,|M|)\) pixels for a mask \(M\), or with a single superpixel, is merged into the cluster closest in angle, so that no pixel is lost.
\paragraph{Stage 2: magnitude.} Within a Stage~1 group, the level of each connected component is the pixel-weighted median of the L2 norms of its superpixel spectra.
Components whose levels differ by more than a factor of 1.6 are proposed as separate level groups (complete linkage).
A connected component is never divided, so lit and shaded parts of one surface are separated only when they are spatially apart (Sec.~\ref{sec:supp_limits_shadow}).
The split is a proposal: it enters the library only when the annotator accepts it.
The representative HSR of each resulting spectral group is the median reflectance over its pixels at each band.

\begin{table}[t]
  \centering
  \footnotesize
  \setlength{\tabcolsep}{3pt}
  \begin{tabular}{@{}lll@{}}
    \toprule
    Step & Parameter & Value \\
    \midrule
    Superpixels     & segments per component & \(\mathrm{clip}(\lfloor A/40\rfloor, 2, 300)\) \\
                    & compactness            & 5.0 \\
                    & min.\ component / superpixel & 20 / 5\,px \\
                    & spectrum               & per-band median \\
    Stage 1         & distance, linkage      & cosine, average \\
                    & threshold              & 0.05 (18.2\(^\circ\)) \\
                    & min.\ group (px, superpixels) & \(\max(100, 0.01|M|)\), 2 \\
    Stage 2         & level                  & median L2 norm \\
                    & ratio, linkage         & 1.6, complete \\
    \bottomrule
  \end{tabular}
  \caption{\textbf{Parameters of spectral grouping.} \(A\): area of a connected component; \(|M|\): area of the semantic mask. Distances and norms are computed on the valid bands.}
  \label{tab:supp_grouping}
\end{table}
 
\subsection{Verification}
\label{sec:supp_ann_verify}
 
\begin{figure*}[!t]
  \centering
  \includegraphics[width=\linewidth]{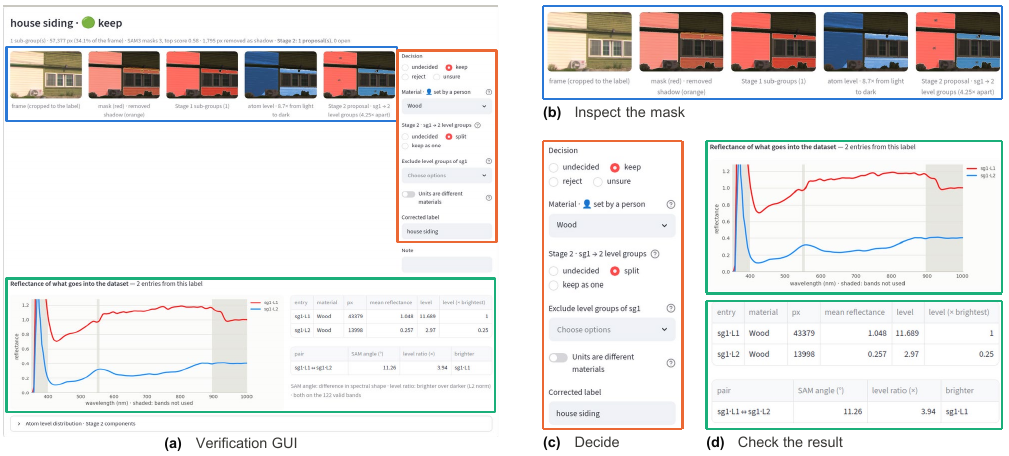}
  \caption{\textbf{Verification interface} for one semantic mask (`house siding'). (a)~The full screen, with its three parts outlined and enlarged in (b)--(d).
  (b)~Views of the mask.
  (c)~Decision on the mask.
  (d)~Library entries that the decision adds.}
  \label{fig:supp_verify_tool}
\end{figure*}
 
Annotators verify every scene in the interface of \cref{fig:supp_verify_tool}(a).
For a scene, they first judge the capture: usable, or excluded as blurred, duplicated, or with implausible reflectance, for which the interface reads \(R\) under points or boxes drawn on the image.
They then verify each semantic mask of the scene in the three parts of \cref{fig:supp_verify_tool}(b)--(d).
 
\paragraph{(b) Inspecting the mask.}
\Cref{fig:supp_verify_tool}(b) shows the scene cropped to the mask, the mask with the shadow removed from it (orange), the Stage~1 groups, the level of each superpixel, and the Stage~2 proposal.
The annotator checks that the mask covers the labeled region, that the removed shadow is correct, and whether the proposed groups correspond to distinct surfaces.
In the example, the siding has a single Stage~1 group, whose superpixels differ by a factor of 8.7 in level, and Stage~2 proposes two level groups, \(4.25\times\) apart, that correspond to the white and the green parts of the siding.
A wrong shadow mask is corrected by clicks, which rerun the segmentation model.
 
\paragraph{(c) Deciding.}
In \cref{fig:supp_verify_tool}(c), the annotator keeps or rejects the mask, giving a reason for a rejection (Sec.~\ref{sec:supp_ann_guideline}).
For a kept mask, the annotator sets the pseudo-material, which is otherwise read from the words of the label; answers the Stage~2 proposal by splitting the group into its level groups or keeping it as one; excludes groups that do not belong to the object; marks the groups as different materials when they differ in material rather than in shade, so that each receives its own pseudo-material; and corrects the label when the phrase is wrong or too generic.
In the example, the annotator keeps the mask, sets wood, and accepts the split.
 
\paragraph{(d) Checking the result.}
\Cref{fig:supp_verify_tool}(d) shows the HSRs of the library entries that the decision adds, with their pseudo-material, size, and level, and the spectral angle and magnitude ratio between them.
Here, the two level groups lie \(11.3^\circ\) apart, within the angle threshold of Stage~1, but their magnitude ratio of 3.9 exceeds 1.6, so they enter the library as two spectral groups of wood.
Shaded bands are not valid and are not used.
 
Nothing enters the library by default: a mask that nobody decided is not exported, and every decision is saved immediately.
\Cref{tab:supp_ann_stats} summarizes the decisions; the median time between two consecutive scenes is 39\,s.
 
\begin{table}[t]
  \centering
  \footnotesize
  \setlength{\tabcolsep}{4pt}
  \begin{tabular}{@{}lr@{}}
    \toprule
    \multicolumn{2}{@{}l}{\emph{Scenes}} \\
    reviewed                                      & 1,191 \\
    \quad kept with library entries / without library entries     & 506 / 365 \\
    \quad excluded (reflectance / dupl. / blur / other) & 284 / 18 / 16 / 2 \\
    \midrule
    \multicolumn{2}{@{}l}{\emph{Semantic masks}} \\
    proposed                                      & 5,324 \\
    \quad kept / rejected / not decided           & 2,434 / 1,026 / 1,864 \\
    in the library (renamed)                      & 1,509 (257) \\
    \midrule
    \multicolumn{2}{@{}l}{\emph{Spectral groups}} \\
    Stage~1 groups of kept masks (excluded)       & 1,895 (250) \\
    Stage~2 proposals accepted / rejected         & 223 / 139 \\
    in the library (Stage~1 / level groups)       & 1,884 (1,422 / 462) \\
    \midrule
    \multicolumn{2}{@{}l}{\emph{Pseudo-material of library groups}} \\
    set by annotator / from label words / undetermined & 361 / 982 / 541 \\
    \bottomrule
  \end{tabular}
  \caption{\textbf{Verification decisions.} Kept masks that are not in the library belong to scenes excluded later, or all of their groups were excluded. Undetermined includes 19 groups that an annotator marked as such.}
  \label{tab:supp_ann_stats}
\end{table}
 
\subsection{Labeling Guideline}
\label{sec:supp_ann_guideline}
 
The annotators follow the rules below; the interface shows the options and their help texts next to each control.
 
\paragraph{Semantic masks.}
A mask is kept when its label names the region and the mask covers it without large leaks into other regions.
It is rejected when the label is wrong, the mask is poor or too small to yield a reliable spectrum, the mask mixes several materials that its groups do not separate, a shadow is left in it or removed wrongly, or it duplicates another mask of the scene.
A wrong shadow mask is corrected with clicks rather than by rejecting the mask.
When unsure, an annotator leaves the mask undecided, and an undecided mask is not exported.
 
\paragraph{Semantic labels.}
A label is an open-vocabulary English noun phrase that names what the region is, not how it looks.
The annotator renames a phrase only when it is wrong or too generic, \eg, `ground' to `pavement', and keeps a material word when the material is visible, \eg, `brick wall'.
Plural forms and synonyms are not corrected by hand; they are merged afterwards by rule (Sec.~\ref{sec:supp_ann_text}).
 
\paragraph{Spectral groups.}
A Stage~1 group is excluded when it does not belong to the labeled object, \eg, a window frame inside a wall mask.
A Stage~2 proposal is accepted when the level groups correspond to distinct surfaces of the object, and rejected when the difference in level comes from noise or a small region.
When the groups of one mask differ in material rather than in shade or wear, as brick next to concrete, the annotator assigns a pseudo-material to each group; this occurred for 20 masks.
 
\paragraph{Pseudo-materials.}
The pseudo-material categories (\cref{tab:supp_taxonomy}) follow the composition-level taxonomy of~\cite{beveridge2025hierarchical}, with rubber, sky, and water added.
The pseudo-material describes what the surface is made of, judged from the image.
Until an annotator chooses, the category is read from the words of the label (\eg, `brick wall' gives brick).
A group remains undetermined when neither the label nor the image settles the material, as for painted or coated surfaces and distant objects.
 
\begin{table}[t]
  \centering
  \footnotesize
  \setlength{\tabcolsep}{3pt}
  \begin{tabular}{@{}lp{0.56\columnwidth}r@{}}
    \toprule
    Pseudo-material & Definition & Groups \\
    \midrule
    Vegetation & leaves, grass, bushes, trees & 382 \\
    Sky        & sky and clouds              & 172 \\
    Stone      & natural stone, rock, gravel               & 112 \\
    Wood       & wood : planks, beams, decks                   & 102 \\
    Asphalt    & bituminous road surface                               & 100 \\
    Metal      & steel, iron, aluminum, painted or bare                &  87 \\
    Concrete   & cement concrete                             &  84 \\
    Plastic    & molded or sheet plastic, vinyl                        &  76 \\
    Glass      & glass panes, windows, mirrors                         &  68 \\
    Brick      & fired-clay brick masonry and paving                   &  45 \\
    Ceramic    & roof, wall, and floor tiles; glazed clay              &  27 \\
    Water      & sea, river, pond, puddle                              &  26 \\
    Soil       & dirt, mud                                 &  22 \\
    Sand       & beach, playground, sandy ground                       &  18 \\
    Textile    & fabric: flags, banners, awnings, tarps                &  15 \\
    Rubber     & tires, hoses, mats                                    &   7 \\
    \midrule
    Undetermined & material not decided from the label or the image  & 541 \\
    \bottomrule
  \end{tabular}
  \caption{\textbf{Pseudo-material categories} and the number of spectral groups of each in the library (1,884 in total).}
  \label{tab:supp_taxonomy}
\end{table}

%% file: sec_supp/D_statistics.tex
\section{Additional Dataset Statistics}
\label{sec:supp_stats}
 
This section describes the diversity of the released scenes and extends the statistics of Fig.~2 of the main paper.
 
\begin{figure*}[!t]
  \centering
  \includegraphics[width=\linewidth]{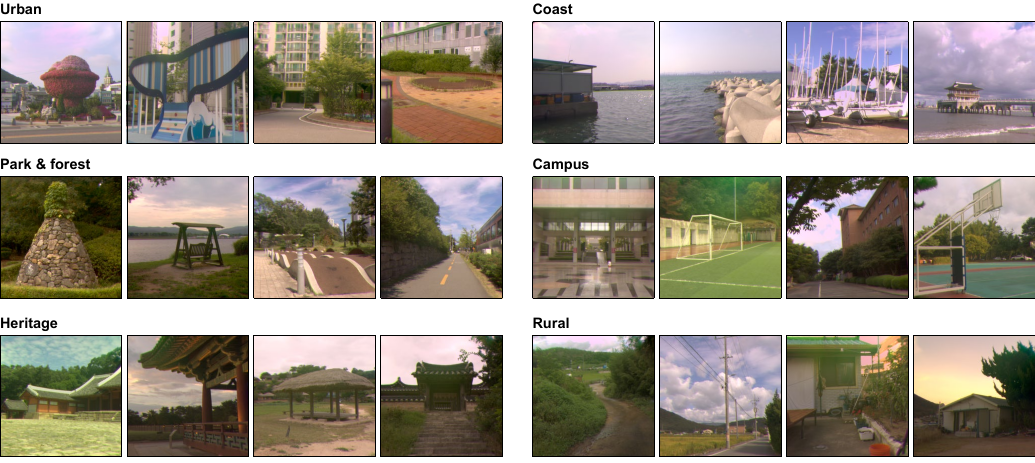}
  \caption{\textbf{Example scenes of each environment type}, shown as the sRGB rendering of \(R\).}
  \label{fig:supp_env_examples}
\end{figure*}
 
\begin{table}[t]
  \centering
  \footnotesize
  \setlength{\tabcolsep}{4pt}
  \renewcommand{\arraystretch}{1.15}
  \begin{tabular}{@{}l>{\raggedright\arraybackslash}p{0.56\columnwidth}r@{}}
    \toprule
    Environment & Definition & Scenes \\
    \midrule
    \textbf{Urban}          & streets, apartment, shops      & 190 \\
    \textbf{Coast}          & beach, seaside village, harbor                     & 148 \\
    \textbf{Park \& forest} & parks, riverside, forest camping site                  & 158 \\
    \textbf{Campus}         & university campus                                      & 108 \\
    \textbf{Heritage}       & palace, folk village, heritage park            & 208 \\
    \textbf{Rural}          & farmland, rice fields, countryside village &  59 \\
    \midrule
    Total                   &                                                        & 871 \\
    \bottomrule
  \end{tabular}
  \caption{\textbf{Environment types of the released scenes.} A type is assigned per session, or per illumination group where a session spans several environments.}
  \label{tab:supp_metadata}
\end{table}
 
\subsection{Scene Diversity}
\label{sec:supp_stats_scenes}
 
The 871 released scenes come from 22 sessions on 15 days between April and November 2026, captured between 07:45 and 18:59 local time.
Each scene is labeled with an environment type and a sky condition (Sec.~\ref{sec:supp_spec_scene}).
\Cref{tab:supp_metadata} defines the environment types and counts their scenes, and \cref{fig:supp_env_examples} shows examples of each.
Heritage sites and urban areas contribute the most scenes, and rural areas the fewest.
The sky is sunny in 469 scenes, cloudy (overcast or mostly cloudy, without rain) in 321, and rainy (rain, or wet ground just after rain) in 52; the 29 scenes captured at or after 18:30 are labeled dusk, whatever the sky.
 
\begin{figure*}[!t]
  \centering
  \includegraphics[width=\linewidth]{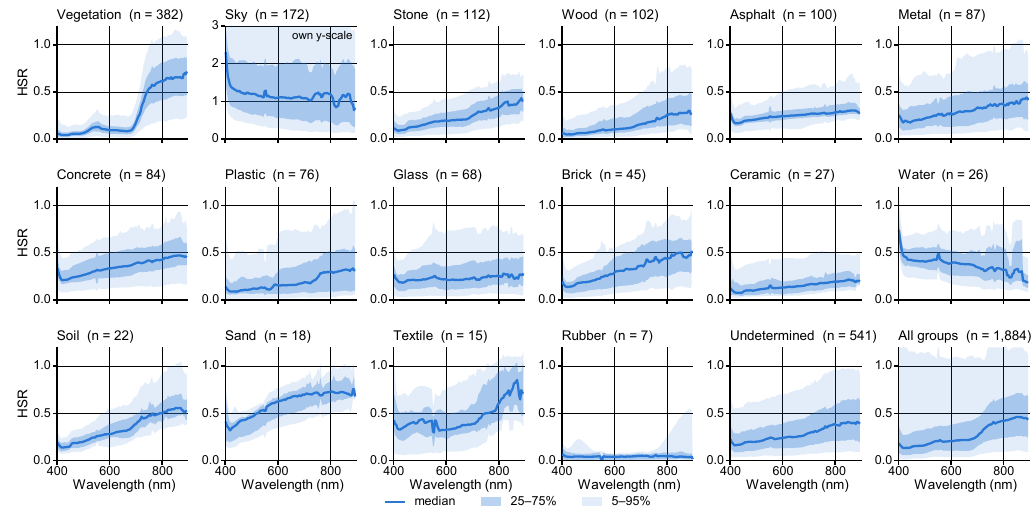}
  \caption{\textbf{HSR per pseudo-material.} Median, 25--75\%, and 5--95\% ranges of the representative HSRs at each band; \(n\): number of spectral groups. Bands valid in fewer than 20\% of the groups of a category are not drawn. The sky panel has its own vertical scale.}
  \label{fig:supp_material_dist}
\end{figure*}

\subsection{Samples per Semantic Label}
\label{sec:supp_stats_labels}

The 188 semantic labels of the library are long-tailed (Fig.~2(g) of the main paper): the ten most frequent labels hold 47\% of the 1,884 spectral groups, and the 31 labels that occur in at least 10 scenes hold 74\%, whereas 83 labels occur in a single scene, such as `lighthouse', `seesaw', or modified phrases like `wooden stairs' that are not merged into their head noun (Sec.~\ref{sec:supp_ann_text}).
A scene has one to seven semantic masks (median three), and 81\% of the masks form a single spectral group (Fig.~2(e) of the main paper).
A label has more spectral groups than masks when its instances differ in material, orientation, or what they reflect, as for `roof' (43 masks, 77 groups), `wall' (60, 92), and `window' (34, 60), and 31 labels span more than one determined pseudo-material, \eg, `pole' (concrete, metal, wood, and plastic) and `fence' (wood, metal, and concrete).
 
\subsection{Spectral Distribution per Pseudo-Material}
\label{sec:supp_stats_material}
 
\Cref{fig:supp_material_dist} shows the distribution of the representative HSRs of each pseudo-material.
Vegetation has the most distinctive shape, with the red edge near 700\,nm, and the narrowest spread among the large categories.
Built materials, such as stone, concrete, asphalt, and brick, share a gently rising shape and overlap strongly in magnitude, and the spread within a category is often larger than the difference between categories.
Glass and water have no characteristic shape of their own, as they reflect or transmit their surroundings.
The sky exceeds 1 because it is brighter than the Spectralon target, as do some clouds and specular or sunlit surfaces; \(R\) is not clipped.
 

%% file: sec_supp/E_applications.tex
\section{Additional Uses of the Semantic--HSR Library}
\label{sec:supp_app}

The main paper uses the library to analyze the semantic--HSR relation (Sec.~5 of the main paper).
This section shows further uses, each resting on a property that other hyperspectral datasets lack (Tab.~1 of the main paper):
spectra of everyday semantic regions measured in the wild (\cref{sec:supp_app_lab}),
label-wise HSR distributions (\cref{sec:supp_app_verify}),
and outdoor reflectance up to 900\,nm with semantic labels (\cref{sec:supp_app_bench}).
The first two are case studies; the third uses our library as a class-wise benchmark for RGB-to-HSR reconstruction.

\subsection{Comparison with a Laboratory Library}
\label{sec:supp_app_lab}
 
\begin{figure}[!t]
  \centering
  \includegraphics[width=\columnwidth]{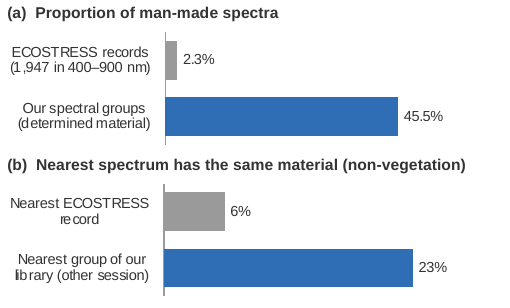}
  \caption{\textbf{A laboratory library and our library.}
  (a)~Proportion of man-made spectra in ECOSTRESS~\cite{meerdink2019ecostress} and in our library.
  (b)~For a spectral group of a pseudo-material other than vegetation that has an ECOSTRESS class, how often the nearest ECOSTRESS record, or the nearest spectral group of our library from another capture session, has the same material.}
  \label{fig:supp_app_lab}
\end{figure}
 
\begin{figure}[!t]
  \centering
  \includegraphics[width=\columnwidth]{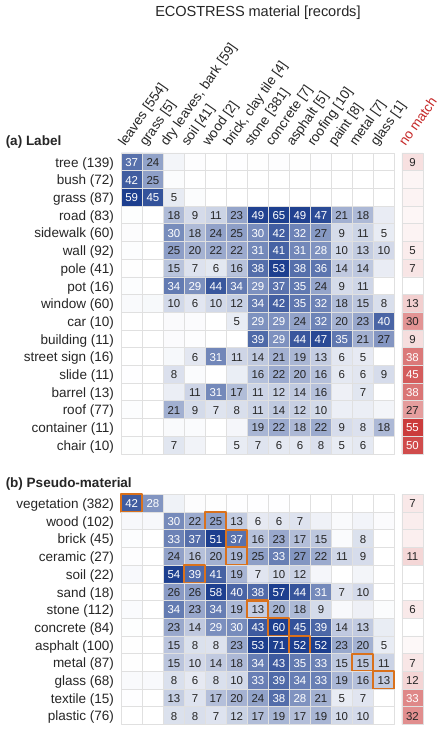}
  \caption{\textbf{Labels and pseudo-materials against ECOSTRESS classes.}
  Probability (\%) that a spectral group (rows; number of spectral groups) and a record of an ECOSTRESS class~\cite{meerdink2019ecostress} (columns; number of records) are within $8^\circ$ in spectral angle; empty cells: below 5\%.
  No match: spectral groups with no record of these classes within $8^\circ$.
  (a)~Semantic labels; (b)~pseudo-materials, with the cells where both name the same material outlined.}
  \label{fig:supp_app_library}
\end{figure}
 
Sec.~5.3 of the main paper notes that laboratory libraries cover few of the materials in everyday scenes.
Of the 1{,}947 ECOSTRESS~\cite{meerdink2019ecostress} records in our spectral range, 45 (2.3\%) are man-made and none is plastic or textile, whereas 45.5\% of our spectral groups with a determined pseudo-material are man-made (Fig.~\ref{fig:supp_app_lab}(a)).
For a spectral group of a pseudo-material other than vegetation that has an ECOSTRESS class, the nearest ECOSTRESS record belongs to that class only 6\% of the time, whereas the nearest spectral group of our library from another capture session shares its pseudo-material 23\% of the time (Fig.~\ref{fig:supp_app_lab}(b)).
 
Fig.~\ref{fig:supp_app_library} compares shape with spectral angle. A spectral group and a record match when their spectral angle is below $8^\circ$, close to the median angle between two spectral groups of one label ($8.6^\circ$; per label in Tab.~2 of the main paper).
Materials with a distinctive shape find their counterpart: vegetation matches leaf records, and concrete matches concrete records best (60\%).
Gray materials do not: asphalt, metal, and glass resemble concrete, stone, asphalt, and roofing records alike, and asphalt even matches concrete records more often than asphalt records (71\% against 52\%).
Plastic and textile have no ECOSTRESS class, and for many man-made objects, such as containers, chairs, and slides, about half of the spectral groups have no similar record at all (last column).
ECOSTRESS records are also named by material class, so they cannot link an HSR to an object such as a `road' or a `wall'; our library complements them with the spectra of semantic regions as they occur in real scenes.

\subsection{Checking a Segmented Region in Reflectance}
\label{sec:supp_app_verify}

\begin{figure}[!t]
  \centering
  \includegraphics[width=\columnwidth]{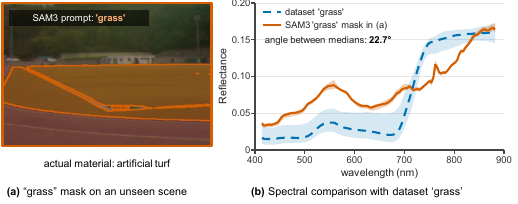}
    \caption{\textbf{Checking a segmented region in reflectance.}
      (a)~A new capture of artificial turf, masked as `grass' by a segmentation model~\cite{carion2026sam}.
      (b)~HSR of the mask (orange) against the `grass' of our library (blue, dashed): medians at each band, with the 25--75\% range of the mask and the 25--75\% range of the library.}
  \label{fig:supp_app_verify}
\end{figure}

Sec.~5.4 of the main paper shows that a grass field and artificial turf share their sRGB color but not their HSR.
A segmentation model that works on appearance therefore cannot tell them apart: in Fig.~\ref{fig:supp_app_verify}, SAM~3~\cite{carion2026sam}, the segmentation model of our pipeline (\cref{sec:supp_ann_seg}), masks a new capture of artificial turf as `grass'.
The label-wise HSR distribution of the library serves as a reference for checking such a mask.
The HSR of the mask lacks the red edge of the library's grass, and its median lies $22.7^\circ$ from theirs, beyond the $18^\circ$ of our similarity criterion (Sec.~4.1 of the main paper).

\subsection{Class-Wise Evaluation of RGB-to-HSR Reconstruction}
\label{sec:supp_app_bench}

Existing RGB-to-HSR benchmarks score a model with a single number per image, on scenes that are indoors or limited to the visible range~\cite{yasuma2010generalized,arad2022ntire}; they show how well a model reconstructs, but not on which objects it fails.
Our library pairs outdoor reflectance up to 900\,nm with a semantic label for every spectral group, so it can serve as a benchmark that scores reconstruction per semantic class.
Here we use it to evaluate two networks per class, to locate the classes that current models reconstruct poorly, and to examine why they fail.

\subsubsection{Setup}
\label{sec:supp_app_bench_setup}

We split the 18 capture sessions of the 505 library scenes into three folds; a test session is never used for training or validation.
The RGB input is rendered from the measured reflectance with the CIE 1931 color-matching functions, using only the bands below 700\,nm (\cref{sec:supp_spec_scene}). From it, each model reconstructs 122 bands from 414 to 898\,nm.

As a representative reconstruction model, we use MST++~\cite{cai2022mst++}, which models global context with spectral-wise attention.
Because it was trained on visible-range data only (ARAD-1K~\cite{arad2022ntire}, 400--700\,nm), we initialize it from its ARAD-1K weights and train it on our library.
As a baseline, we build a typical residual CNN and train it from scratch.
Both networks are trained with the same crops, loss, schedule, and training time per fold, and the checkpoint is selected on a validation session.
We report MRAE over 414--898\,nm (VIS+NIR) and over the NIR alone (702--898\,nm), which the input does not observe, together with the spectral angle (SAM) over 414--898\,nm.
Each spectral group of the library (Sec.~4.1 of the main paper) is scored by the mean over its pixels, and a label by the mean over its spectral groups; the whole-image score averages all valid pixels of a scene, as a benchmark without labels would.

\subsubsection{Class-Wise Scores}
\label{sec:supp_app_bench_quant}

\begin{table}[t]
  \centering
  \caption{\textbf{RGB-to-HSR reconstruction per semantic label.}
  MRAE over 414--898\,nm (VIS+NIR) and over the NIR (702--898\,nm), and spectral angle (SAM, degrees) over 414--898\,nm, of the residual CNN (CNN) and MST++~\cite{cai2022mst++} on the test sessions.
  Labels with at least 15 spectral groups, each scored by the mean over its spectral groups and sorted by the mean NIR MRAE of the two networks.
  Bold: the lower value of the two networks.}
  \label{tab:supp_app_bench}
  \footnotesize
  \setlength{\tabcolsep}{5pt}
  \resizebox{\columnwidth}{!}{%
  \begin{tabular}{l cc cc cc}
    \toprule
    & \multicolumn{2}{c}{MRAE (VIS+NIR)} & \multicolumn{2}{c}{MRAE (NIR)} & \multicolumn{2}{c}{SAM ($^\circ$)} \\
    \cmidrule(lr){2-3}\cmidrule(lr){4-5}\cmidrule(lr){6-7}
    Label & CNN & MST++ & CNN & MST++ & CNN & MST++ \\
    \midrule
    \textit{Whole image} & 0.160 & \textbf{0.158} & 0.284 & \textbf{0.263} & 9.32 & \textbf{8.26} \\
    \midrule
    road & \textbf{0.076} & 0.085 & \textbf{0.136} & 0.144 & 5.55 & \textbf{5.53} \\
    pavement & \textbf{0.082} & 0.087 & 0.151 & \textbf{0.147} & 6.04 & \textbf{5.91} \\
    sidewalk & 0.091 & \textbf{0.090} & 0.165 & \textbf{0.152} & 6.30 & \textbf{6.07} \\
    brick wall & \textbf{0.102} & 0.106 & 0.164 & \textbf{0.163} & 6.52 & \textbf{6.41} \\
    dirt & 0.112 & \textbf{0.102} & 0.202 & \textbf{0.154} & 7.81 & \textbf{5.82} \\
    door & \textbf{0.096} & 0.112 & \textbf{0.180} & 0.203 & \textbf{6.43} & 7.74 \\
    pot & 0.122 & \textbf{0.121} & 0.197 & \textbf{0.186} & 7.31 & \textbf{7.06} \\
    wall & \textbf{0.109} & 0.119 & \textbf{0.192} & 0.195 & 6.76 & \textbf{6.74} \\
    stair & \textbf{0.115} & 0.124 & \textbf{0.205} & 0.215 & 7.63 & \textbf{7.39} \\
    water & \textbf{0.090} & 0.156 & \textbf{0.159} & 0.301 & \textbf{5.48} & 7.50 \\
    pole & \textbf{0.136} & 0.138 & 0.235 & \textbf{0.229} & 8.68 & \textbf{8.35} \\
    bench & \textbf{0.137} & 0.151 & \textbf{0.236} & 0.247 & 9.26 & \textbf{8.81} \\
    stone wall & \textbf{0.152} & 0.154 & 0.275 & \textbf{0.250} & 8.34 & \textbf{8.00} \\
    hedge & 0.178 & \textbf{0.165} & 0.295 & \textbf{0.235} & 8.47 & \textbf{6.26} \\
    grass & 0.169 & \textbf{0.154} & 0.300 & \textbf{0.239} & 8.97 & \textbf{6.80} \\
    rock & \textbf{0.130} & 0.170 & \textbf{0.232} & 0.316 & \textbf{8.28} & 8.42 \\
    sculpture & \textbf{0.174} & 0.180 & 0.276 & \textbf{0.274} & 10.24 & \textbf{9.35} \\
    fence & 0.167 & \textbf{0.158} & 0.305 & \textbf{0.264} & 11.23 & \textbf{9.63} \\
    bush & 0.205 & \textbf{0.184} & 0.356 & \textbf{0.288} & 9.35 & \textbf{7.11} \\
    sign & \textbf{0.206} & 0.207 & 0.344 & \textbf{0.336} & 14.12 & \textbf{13.81} \\
    window & \textbf{0.173} & 0.187 & \textbf{0.334} & 0.352 & \textbf{10.21} & 10.76 \\
    roof & \textbf{0.179} & 0.220 & \textbf{0.305} & 0.389 & \textbf{11.01} & 11.51 \\
    tree & 0.232 & \textbf{0.201} & 0.418 & \textbf{0.320} & 13.29 & \textbf{9.11} \\
    signboard & \textbf{0.207} & 0.221 & \textbf{0.370} & 0.391 & \textbf{11.69} & 12.11 \\
    street light & \textbf{0.227} & 0.240 & \textbf{0.400} & 0.423 & 11.27 & \textbf{11.12} \\
    street sign & 0.277 & \textbf{0.236} & 0.482 & \textbf{0.365} & 15.57 & \textbf{14.67} \\
    trunk & 0.238 & \textbf{0.237} & 0.430 & \textbf{0.419} & 14.64 & \textbf{10.72} \\
    \bottomrule
  \end{tabular}}
\end{table}
\begin{figure*}[!t]
  \centering
  \includegraphics[width=\textwidth]{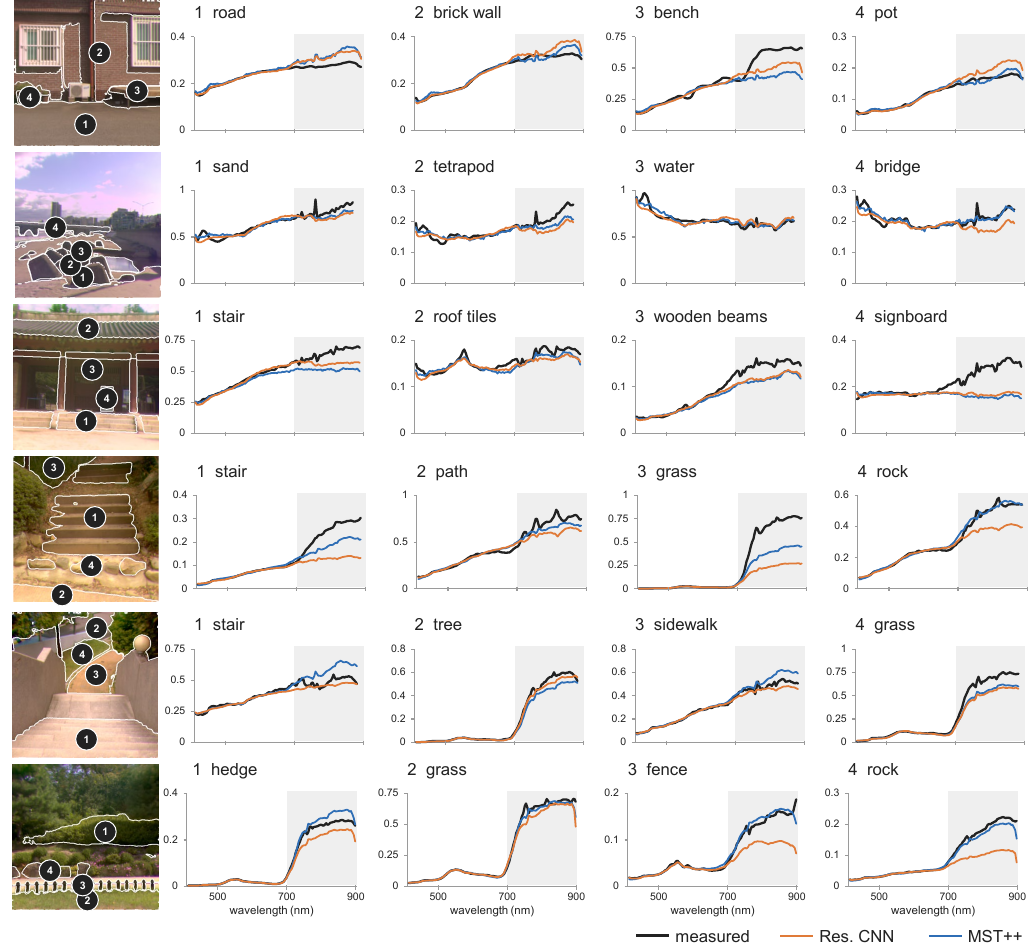}
    \caption{\textbf{Reconstructed HSRs of semantic regions in six test scenes.}
      Each row is a test scene from a different capture session; each panel shows the largest spectral group of one of its four largest labels (numbered).
      Measured HSR (black) and reconstructions by the residual CNN (orange) and MST++~\cite{cai2022mst++} (blue), each by the model whose training sessions exclude the scene. Shaded: NIR.}
  \label{fig:supp_app_bench_scenes}
\end{figure*}

\paragraph{A single score hides the classes.}
On the whole image, the two networks reach almost the same MRAE over 414--898\,nm (0.160 for the residual CNN and 0.158 for MST++), while MST++ is better in the NIR (0.284 and 0.263) and in SAM ($9.32^\circ$ and $8.26^\circ$; \cref{tab:supp_app_bench}).
Per label, however, the NIR MRAE ranges from 0.14 for `road' to above 0.40 for `trunk' and `street light', and the better network depends on the label.
MST++ is better on vegetation (`tree' 0.32 against 0.42, `bush' 0.29 against 0.36, `grass' and `hedge' 0.24 against 0.30) and on `street sign', whereas the residual CNN is better on `water' (0.16 against 0.30) and `roof' (0.31 against 0.39); on most other labels, the two networks are close.
Averaged over labels, the NIR advantage of MST++ vanishes (0.272 and 0.267), as it stems from vegetation, which covers many pixels.

\begin{figure*}[!t]
  \centering
  \includegraphics[width=\textwidth]{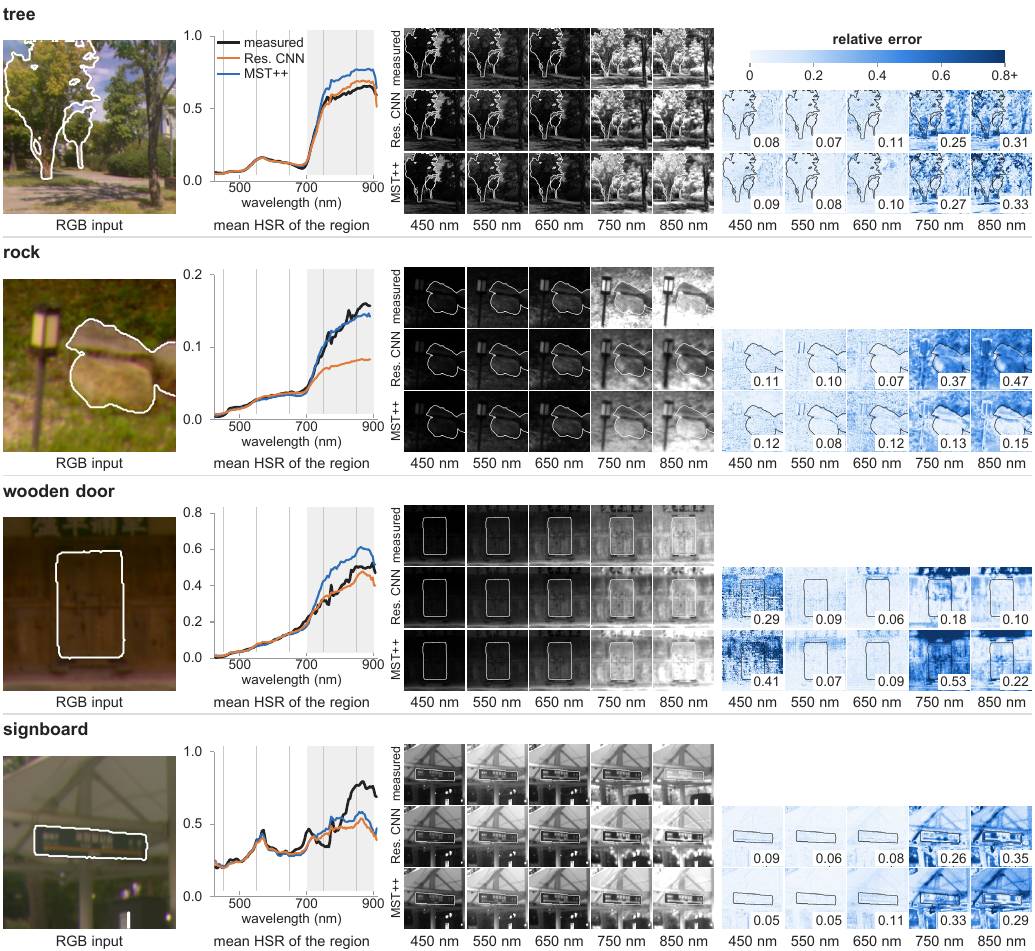}
    \caption{\textbf{Band-wise reconstructions of four semantic regions.}
      Each row shows one test region (white outline) with its semantic label.
      Left: the RGB input and the mean HSR of the region, measured and reconstructed by each network; gray vertical lines mark the five wavelengths of the maps, and the shaded area is the NIR.
      Middle: measured and reconstructed reflectance at these wavelengths, on one gray scale per region.
      Right: relative error maps $|\hat{r}-r|/r$ of each network, on one color scale for all rows; numbers give the mean over the region.}
  \label{fig:supp_app_bench_bands}
\end{figure*}

\paragraph{Which classes are hard.}
Both networks reconstruct the visible range well and fail mainly in the NIR: averaged over pseudo-materials, the MRAE is 0.06--0.09 at 450--650\,nm but 0.21--0.28 at 750 and 850\,nm.
How large the NIR error is depends on the class (\cref{tab:supp_app_bench}).
Ground and walls, such as `road', `pavement', `sidewalk', and `brick wall', stay below 0.17, whereas `sign', `street sign', `signboard', `window', `trunk', and `street light' exceed 0.33 for both networks.
Vegetation is also hard: both networks underestimate its high NIR, the residual CNN by 29\% and MST++ by 15\% on average.

What these classes share is that their color does not tell their NIR: spectral groups of similar color can differ widely in NIR.
To check this, we compare each test spectral group with the training spectral groups of similar color.
The more its NIR-to-visible ratio differs from theirs, the larger the NIR error of MST++ (Spearman $\rho=0.47$ over 1{,}618 spectral groups).
In contrast, the error is unrelated to how many training spectral groups share the label ($\rho=0.00$), so a hard class is not simply a rare one.

\subsubsection{Qualitative Results}
\label{sec:supp_app_bench_qual}

\begin{figure*}[!t]
  \centering
  \includegraphics[width=\linewidth]{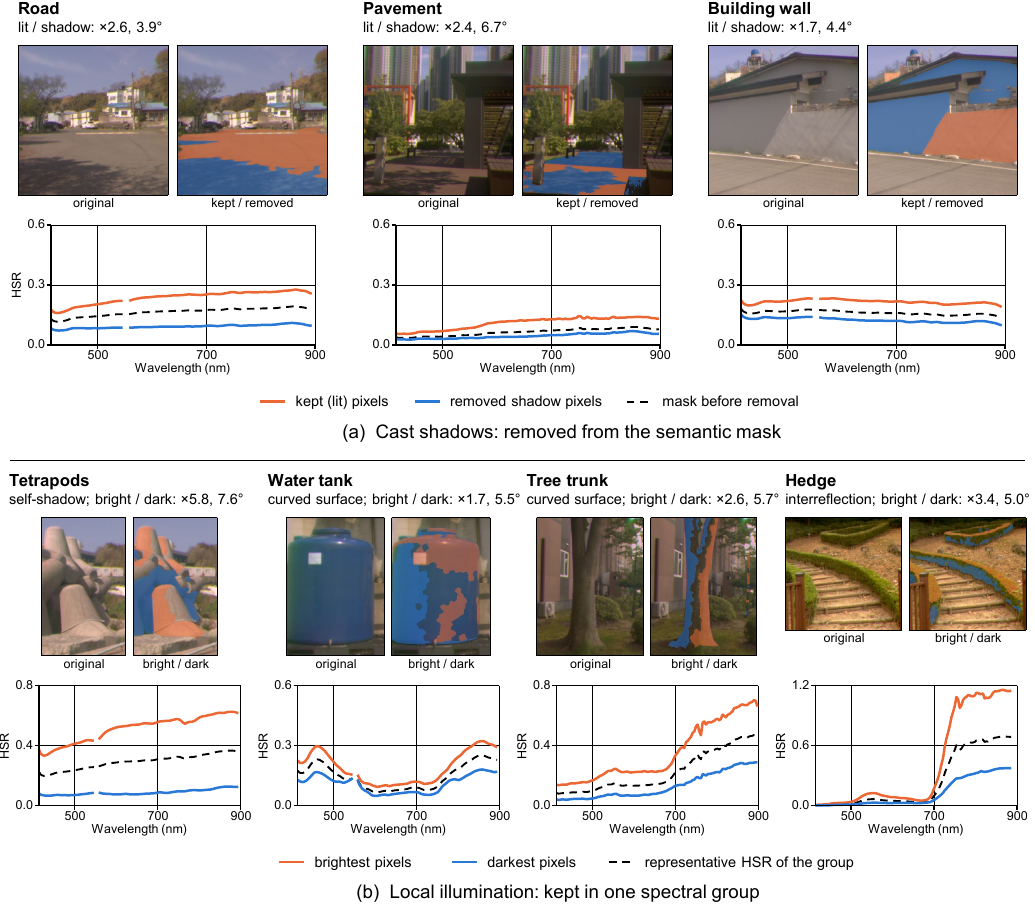}
    \caption{\textbf{Shadows and local illumination.} Each example shows the original sRGB image, an overlay, and the HSRs from 414 to 898\,nm.
      (a)~Cast shadows are removed from the semantic mask (orange: kept; blue: removed); the HSRs are the means over the kept pixels, the removed pixels, and the mask before removal. The shadow of the building wall was missed by the text prompt `shadow' and added by the annotator.
      (b)~Local illumination is kept in one spectral group of the library: the brightest (orange) and darkest (blue) thirds of its pixels, ordered by the magnitude of their superpixels, with the representative HSR of the group (dashed).
      Above each example: magnitude ratio and spectral angle of the two parts; in (b), also the apparent cause.
      Gaps in the HSRs are bands that are not valid for the illumination group of the scene (Sec.~\ref{sec:supp_reflectance}).}
  \label{fig:supp_shadow}
\end{figure*}

\paragraph{Per region.}
\Cref{fig:supp_app_bench_scenes} shows the reconstructed HSRs of the regions in six test scenes.
Both networks follow every region in the visible range, whereas in the NIR the result depends on the class.
Road, brick wall, sand, path, and water are reconstructed closely.
Regions whose NIR rises without a cue in RGB, such as the signboard of row~3 and the bench of row~1, are underestimated by both networks.
Vegetation varies between scenes: the grass of row~6 is reconstructed closely, whereas the dark grass of row~4 is underestimated by both.
The networks also differ by class: the residual CNN underestimates the rocks of rows~4 and~6 and the fence of row~6, which MST++ follows closely.

\paragraph{Per band.}
\Cref{fig:supp_app_bench_bands} shows four regions at five wavelengths.
Up to 650\,nm, the error stays low for both networks; at 750 and 850\,nm, it grows in every region for at least one network.
The maps show the same class-specific failures as \cref{fig:supp_app_bench_scenes}: the residual CNN underestimates the NIR of the rock, MST++ overestimates that of the wooden door at 750\,nm, and both miss the NIR rise of the signboard.
For the tree, the mean reconstructed NIR is close to the measured one, yet the error at 850\,nm spreads over the canopy: neither network reproduces how NIR varies between leaves, which RGB does not show.
In all four regions, the error covers the region as a whole rather than its boundary, so a per-class score summarizes it well.
The high error of the wooden door at 450\,nm comes from its low reflectance there (2\%), which inflates the relative error.

\paragraph{Toward semantic-aware reconstruction.}
A per-image score would rate the two networks as nearly equal, whereas the class-wise benchmark shows where each fails: vegetation for the residual CNN, water and roofs for MST++, and signs and windows for both.
These failures arise mostly where the color of a region does not determine its NIR, which depends instead on what the region is, and not where a class is rare.
Semantic labels, which the library provides for every spectral group, are thus a natural cue to resolve this ambiguity, for example by conditioning reconstruction on a segmentation or on the label-wise HSR distributions of the library.
We leave such semantic-aware reconstruction to future work, for which the library offers both training data and a class-wise evaluation.

%% file: sec_supp/F_limitations.tex
\section{Limitations}
\label{sec:supp_limits}

Eq.~\eqref{eq:supp_reflectance} rests on the shared-illumination assumption of Sec.~3 of the main paper: every pixel of a scene receives the illumination measured on the Spectralon target.
This assumption fails in two ways: the illumination of the whole scene can differ from that of the target, and the illumination can vary within the scene.
 
\subsection{Global Illumination Calibration}
\label{sec:supp_acq_limits}
 
\paragraph{Different illumination of target and scene.}
The target and the scene can receive different illumination, \eg, when the target lies in the shadow of a building while the scene is sunlit; \(L\) is then underestimated, and the HSR of the whole scene is biased upward.
We reduce this risk at capture time: the operator places the target where it receives the same illumination as the scenes to be captured, and captures it again whenever the illumination appears to change (Sec.~\ref{sec:supp_protocol}).
As a change can still go unnoticed, the annotators check the reflectance of every scene in the verification interface (Sec.~\ref{sec:supp_ann_verify}), which reads \(R\) under points or boxes drawn on the image, and exclude the scenes whose reflectance is implausible, such as a ground brighter than the target.
 
\paragraph{Orientation of the target.}
The absolute level of \(R\) depends on the orientation of the target relative to the light and to the imaged surface.
The target lies on the ground, so surfaces with a different orientation, such as walls, receive a different irradiance.
Spectral shape is far less affected than magnitude; this is one reason why the similarity of the main paper (Sec.~4.1) compares spectral angle separately from magnitude and tolerates a magnitude ratio of up to 1.6.

\subsection{Shadows and Local Illumination}
\label{sec:supp_limits_shadow}
 
A single global spectrum \(L\) divides every pixel of a scene.
Cast shadows, where the illumination clearly differs from that on the target, are removed from the semantic masks (Sec.~\ref{sec:supp_ann_seg}); this affects 139 semantic masks in 130 of the 506 scenes of the library.
In \cref{fig:supp_shadow}(a), the removed shadow is 1.7 to 2.6 times darker than the lit part of the same surface, while its spectral shape differs by only 3.9--6.7\(^\circ\); keeping it would lower the mean HSR of the road by a factor of 1.4.
When the text prompt misses a shadow, as for the building wall, the annotator adds it with clicks.
 
Illumination that varies within an object cannot be removed in the same way: self-shadowing, shading on curved or rough surfaces, occlusion inside foliage and crevices, and interreflection between nearby surfaces.
In such regions, \(R\) mixes the reflectance of the surface with its local illumination, so a darker HSR may come from a darker material or from less light.
\Cref{fig:supp_shadow}(b) splits single spectral groups into their brightest and darkest thirds.
The faces of the tetrapods that appear to be turned away from the sun are 5.8 times darker than the sunlit faces, and the far sides of a tank and of a trunk 1.7 and 2.6 times darker.
Their spectral angles stay within 7.6\(^\circ\), so they remain one spectral group, and Stage~2 does not split them, since it never divides a connected component (Sec.~\ref{sec:supp_ann_group}).
Interreflection can also change the spectral shape: inside the hedge, light transmitted and reflected by leaves illuminates other leaves, and the shaded side appears relatively brighter in the near infrared than the sunlit top, as leaves transmit near-infrared light far more than visible light.
This ambiguity is inherent to estimating reflectance with a single illumination measurement per scene, and part of the spectral variability within a semantic label (Sec.~5.1 of the main paper) may stem from it.